%% file: main.tex
\documentclass[10pt,twocolumn,letterpaper]{article}
\usepackage{colortbl}
\usepackage[pagenumbers]{cvpr} 

\input{preamble}
\definecolor{cvprblue}{rgb}{0.21,0.49,0.74}
\usepackage[pagebackref,breaklinks,colorlinks,allcolors=cvprblue]{hyperref}

\def\confName{CVPR}
\def\confYear{2027}

\title{Beyond Activation Snapshots: Interpreting Sparse Autoencoder Features through Natural Visual Trajectories}

\author{
Jiayuan Zhang \qquad Quanshi Zhang\\
Shanghai Jiao Tong University\\
{\tt\small \{jiayuan.zhang,zqs1022\}@sjtu.edu.cn}
}

\makeatletter
\g@addto@macro\@maketitle{%
    \begin{center}
        \includegraphics[width=\textwidth]{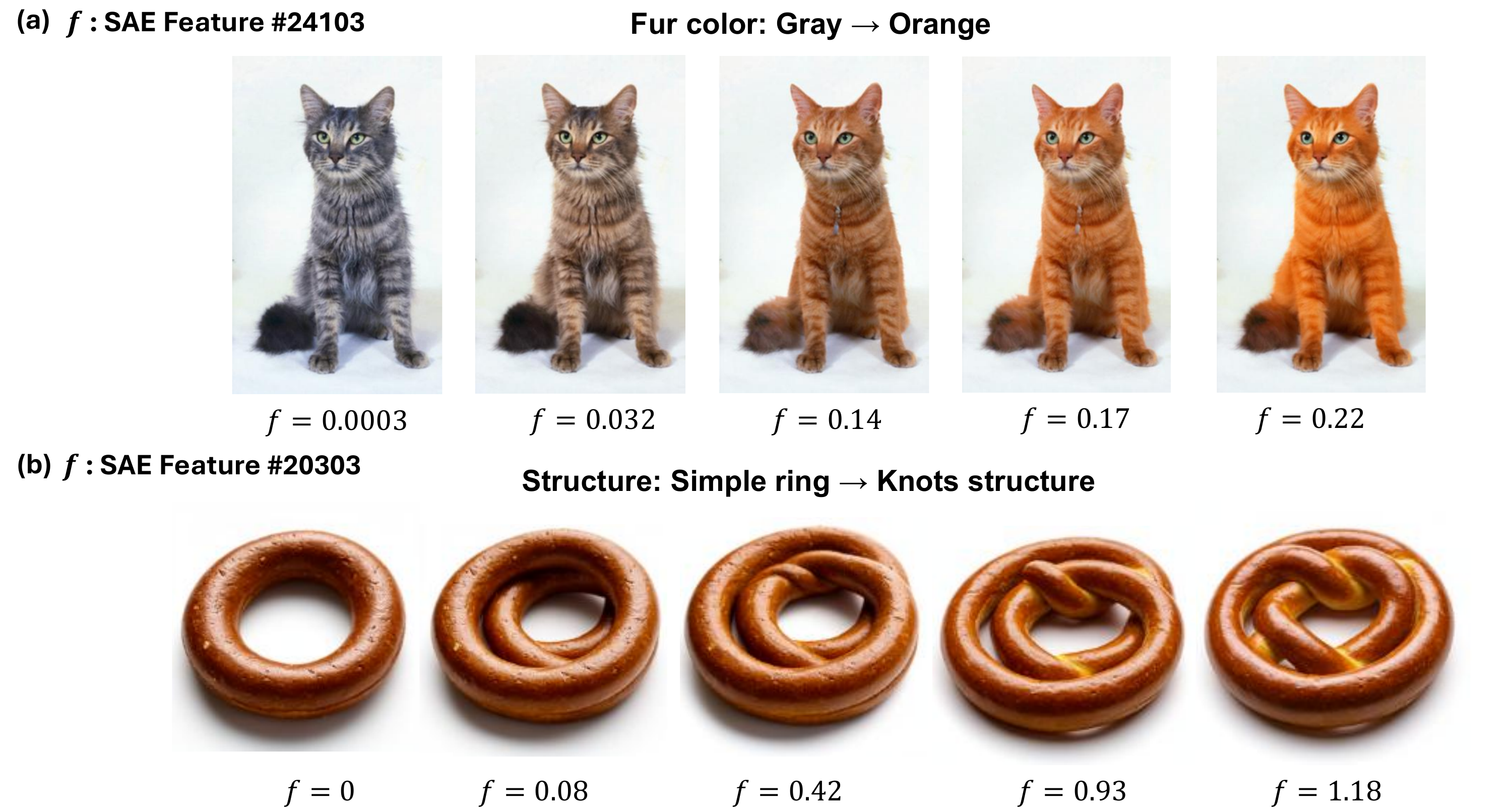}
        \captionof{figure}{\textbf{Natural visual trajectories reveal fine-grained semantics of SAE features.} Our method generates sequences of natural images in which interpretable visual attributes change gradually while maintaining a consistent visual context. (a) Feature 24103 exhibits a gradual shift from gray to orange fur. (b) Feature 20303 responds to increasingly intertwined ring structures. The values below each image indicate the corresponding feature activations measured by the frozen SAE.}
        \label{fig:overview}
    \end{center}
}
\makeatother

\begin{document}
\maketitle
\input{sec/0_abstract}    
\input{sec/1_intro}
\input{sec/2_related_work}

\input{sec/3_preliminaries}

\input{sec/4_method}

\input{sec/5_experiments}

\input{sec/6_conclusion}

\section*{LLM Usage Statement}

ChatGPT was used to assist with paper writing, code writing, and auto-benchmarking. It also helped authors to search for relevant works and help assess novelty. All generated content was verified by authors. All other scientific content, experimental results, and conclusions were independently developed and verified by the authors.

{
    \small
    \bibliographystyle{ieeenat_fullname}
    \bibliography{main}
}

\input{sec/X_suppl}

\end{document}

%% file: sec/0_abstract.tex
\begin{abstract}
Sparse autoencoders (SAEs) help interpret visual representations, but highly activating images often contain multiple correlated attributes, obscuring the meaning of individual features.
We propose natural visual trajectories that reveal how image content changes with SAE responses within a shared context.
Our key insight is that feature-related changes tend to recur across generations, while unrelated changes vary.
We exploit this consistency by searching a pretrained diffusion model for images with different SAE responses. We then use LoRA with SAE response conditioning and paired velocity-difference learning to capture shared visual changes across these images.
Spatial guidance further suppresses unrelated changes.
The resulting trajectories help identify which visual attributes consistently vary with a feature's response.
\end{abstract}

%% file: sec/1_intro.tex
\section{Introduction}
\label{sec:introduction}

Sparse autoencoders (SAEs) decompose neural representations into sparsely activated features, providing a way to interpret the internal representations of vision models~\citep{huben2024sparse,stevens2025interpretable}.
However, identifying the precise visual semantics of these features remains challenging.
For example, an image of an orange cat may strongly activate an SAE feature, but the response could arise from fur color, texture, shape, or their combination.
High activation alone cannot distinguish these possibilities.
A reliable interpretation therefore requires evidence that separates feature-related visual attributes from incidental ones.

Existing methods provide several forms of evidence for understanding visual features.
Highly activating images reveal what features respond to, while spatial activation maps identify where the responses occur~\citep{fel2023craft}.
Feature visualization further synthesizes inputs that maximize feature activations~\citep{olah2017feature}.
Recent diffusion based methods improve the naturalness of these visualizations~\citep{augustin2024digin,zhou2026energydps}.
However, even a natural looking visualization may contain multiple correlated attributes.
Observing isolated high activation images therefore leaves an important question unanswered: which visual changes are actually associated with the target feature's response?

We address this problem by interpreting SAE features through natural visual trajectories.
Instead of explaining a feature using isolated activation snapshots, we examine how visual content changes across different response levels within a shared context.
For example, a trajectory may reveal a gradual change in fur color or geometric structure while preserving the surrounding appearance (Fig.~\ref{fig:overview}).
Such trajectories provide direct visual evidence of semantic changes without requiring predefined semantic attributes.

To generate these trajectories, we propose a population-based framework that learns shared visual changes from multiple generations.
Given a generated reference image and a target SAE feature, we search the noise space of a pretrained diffusion model to collect natural images with varying feature responses.
These images contain both feature related and incidental variations.
Our key intuition is that as the target SAE response increases, similar visual changes tend to appear across different generations. In contrast, unrelated changes vary from one generation to another. By learning from multiple examples, we learn these shared semantic changes while suppressing unrelated variations.
We therefore train a lightweight LoRA using pairs of images with large response differences and nearby generative latents.
Paired learning captures response-associated changes, while spatial guidance suppresses unrelated visual modifications.
Varying the response condition then produces a visual trajectory within a shared context.

We evaluate our method on SAE features extracted from DINOv2.
Our method generates coherent visual trajectories and achieves an AUROC of 72.92\% in independent semantic transfer evaluation.
We further validate the inferred semantics through targeted visual edits and response prediction on real photographs.
On real ImageNet images, our interpretations achieve 70.1\% response-weighted ranking concordance, compared with 58.1\% for DiG-IN~\cite{augustin2024digin} and 60.3\% for EnergyDPS~\cite{zhou2026energydps}.
Additional experiments on real-image references examine the applicability and limitations of the method beyond generated reference images.

Our main contributions are summarized as follows:
\begin{itemize}
    \item We introduce natural visual trajectories for interpreting SAE features, revealing response-associated semantic changes within a shared visual context rather than relying on isolated activation snapshots.

    \item We propose a population-based learning framework that extracts shared visual changes from generated images, without requiring predefined semantic attributes.

    \item We validate the inferred feature semantics through independent semantic transfer, targeted edits, and real-image response prediction, demonstrating the value of trajectory-based interpretation.
\end{itemize}

%% file: sec/2_related_work.tex
\section{Related Work}

\paragraph{Sparse autoencoders and feature interpretation.}
Sparse autoencoders (SAEs) decompose neural representations into sparse, interpretable features, providing a more fine-grained view of learned representations~\cite{huben2024sparse}.
Feature semantics are commonly inferred from highly activating examples, while recent studies have further investigated their causal roles and evaluated semantic explanations~\cite{stevens2025interpretable,kopf2024cosy}.
However, such interpretations can remain ambiguous when multiple visual attributes co-occur~\cite{ma2026revising}.

\paragraph{Feature visualization and inversion.}
Feature visualization synthesizes images that activate selected model components~\cite{olah2017feature}.
Methods such as MACO improved visual quality through Fourier magnitude constraints, while Feature Accentuation enhanced feature responses in natural reference images~\cite{fel2023unlocking,hamblin2024accentuation}.
Feature inversion reconstructed images from learned representations to investigate the information they retain~\cite{mahendran2015understanding,dosovitskiy2016inverting}.
Recent conditional diffusion methods extended inversion to probabilistic reconstruction.
RCDM generated multiple images from the same representation to study invariance, while FeatInv visualized spatial features and their manipulations~\cite{bordes2021high,neukirch2025featinv}.
However, the resulting visual changes may involve multiple attributes, leaving their semantic interpretation ambiguous and their relationships to individual feature responses unclear. To address this ambiguity, this work aims to reveal clearer, feature-aligned semantic changes.

\paragraph{Response-guided generative visualization.}
Recent diffusion-based methods use model responses to guide image generation.
DiG-IN optimizes model-derived objectives for neuron visualization and counterfactual explanation~\cite{augustin2024digin}, while EnergyDPS formulates SAE feature visualization as a distributional optimization problem balancing naturalness and response fidelity~\cite{zhou2026energydps}.
Related generative explanation methods learned visual transformations or guided image generation using classifier feedback~\cite{singla2019explanation,lang2021stylex,ghandeharioun2021dissect,Guo_2026_CVPR}.
The classifier-based methods focus on explaining class
predictions rather than the semantics of individual SAE features.
Moreover, direct gradient guidance may exploit adversarial perturbations instead of producing meaningful visual changes~\cite{augustin2022diffusion,farid2023latent}.
Even visually plausible edits may alter multiple attributes simultaneously, obscuring their relationships with model responses.
In contrast, this work exploits recurring variations across multiple natural images to reduce semantic ambiguity and reveal the fine-grained visual meaning of SAE features.

%% file: sec/3_preliminaries.tex
\section{Preliminaries}
\label{sec:preliminaries}

\subsection{Sparse autoencoders}
Sparse autoencoders (SAEs) aim to decompose intermediate neural representations into sparse, interpretable features.
Given an image $x$, a frozen vision encoder $E$ produces spatial representations $\mathbf{h}_p(x)\in\mathbb{R}^d$, where $p$ indexes spatial tokens.
An SAE maps each representation into sparse feature activations through a linear transformation followed by a sparsifying nonlinearity:
\begin{equation}
    \mathbf{a}_p(x)
    = \mathcal{S}\left(
        W_{\mathrm{enc}}\mathbf{h}_p(x)
        + \mathbf{b}_{\mathrm{enc}}
    \right),
\end{equation}
where $W_{\mathrm{enc}}\in\mathbb{R}^{K\times d}$, $K$ is the number of SAE features, and $\mathcal{S}$ denotes a sparsifying activation function.
Each coordinate of $\mathbf{a}_p(x)$ represents a learned feature that may correspond to a distinct visual concept.

\subsection{Flow-matching generative models}
Flow-matching models generate images by transporting samples from a noise distribution to a data distribution through a learned velocity field~\cite{lipman2022flow}.
Let $h$ denote a clean image latent and $\epsilon\sim\mathcal{N}(0,I)$ Gaussian noise.
We use the linear path
\begin{equation}
    z_\sigma=(1-\sigma)h+\sigma\epsilon,
    \qquad \sigma\in[0,1],
\end{equation}
where $\sigma=0$ corresponds to the clean latent and $\sigma=1$ to noise.
A neural network $v_\theta(z_\sigma,\sigma,c)$, conditioned on $c$, is trained to predict the target velocity $\epsilon-h$ by minimizing the mean squared prediction error.
At inference time, generation follows
\begin{equation}
    \frac{dz_\sigma}{d\sigma}
    =v_\theta(z_\sigma,\sigma,c),
\end{equation}
integrated from $\sigma=1$ to $\sigma=0$, after which the resulting latent is decoded into an image.
Our method builds on a pretrained flow model and learns how its velocity predictions change under different SAE response conditions.

%% file: sec/4_method.tex
\section{Method}
\label{sec:method}

\begin{figure*}[!t]
    \centering
    \includegraphics[width=\textwidth]{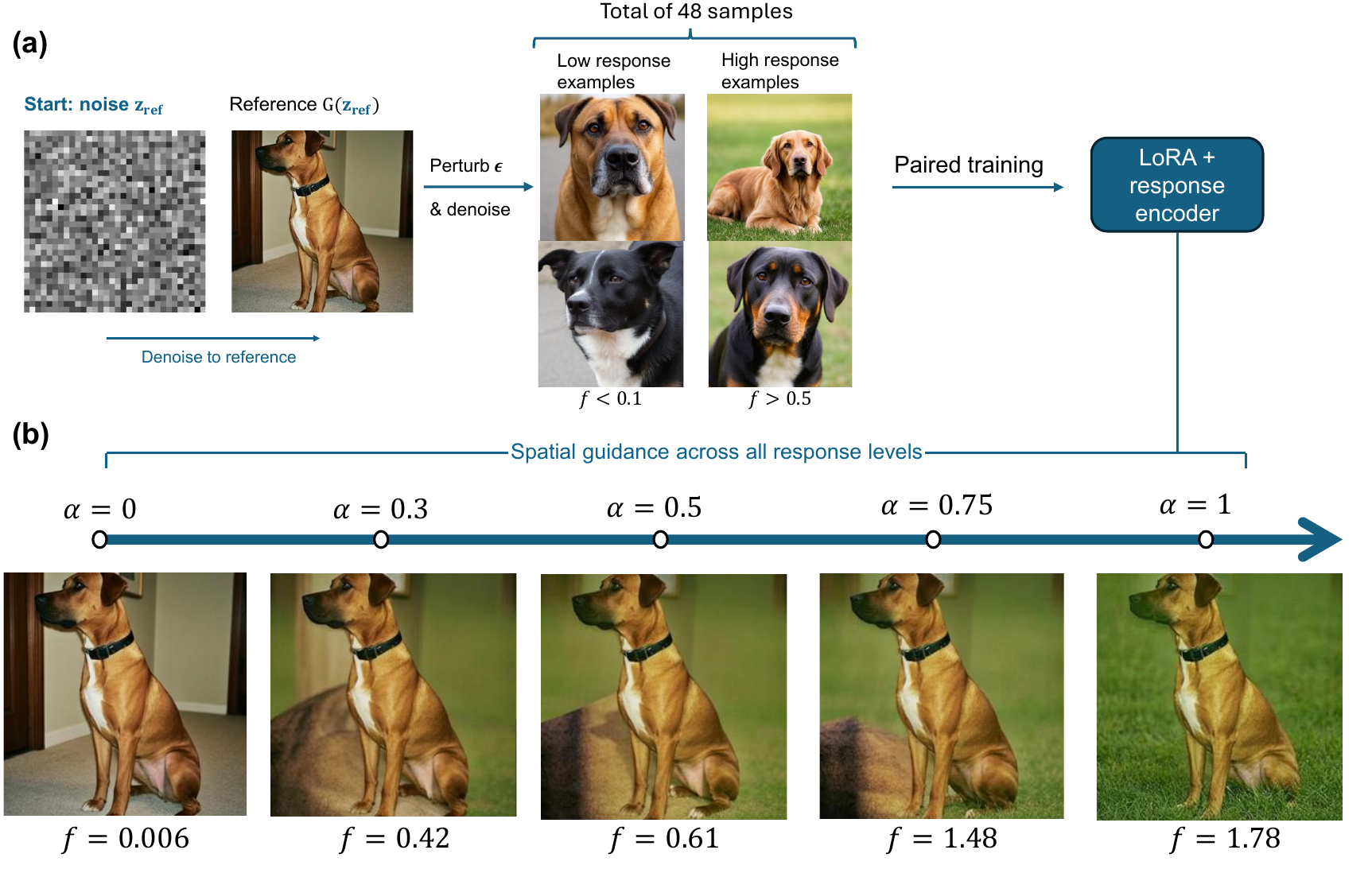}

    \caption{\textbf{Overview of our method.}
    (a) Given a reference image generated by a pretrained diffusion model, we perturb its known initial noise to construct a population with varying SAE feature responses. The population is used to train a model conditioned on SAE responses.
    (b) The trained model generates a coherent visual trajectory by varying the response condition while preserving the reference content. The values below each image indicate the measured SAE feature responses.}

    \label{fig:method_overview}
\end{figure*}

Our method aims to generate natural visual trajectories that reveal the semantics of individual SAE features.
Given a reference image, a target SAE feature, and desired response levels, we seek natural images that achieve these responses while preserving other visual properties.
The key idea is to learn shared visual changes from multiple generated images.
Our method consists of three stages: (1) searching a pretrained diffusion model for images with different feature responses, (2) distilling a shared visual trajectory across these images, and (3) generating coherent visual trajectories with spatial guidance (Fig.~\ref{fig:method_overview}).

\subsection{Population Search in Noise Space}
\label{sec:population}

Given a reference image $x_{\mathrm{ref}}$ and a target SAE feature $k$, we construct a population of natural images with varying feature responses.
We obtain image-level SAE responses by averaging activations across spatial positions:
\begin{equation}
    f_j(x) = \frac{1}{P}\sum_{p=1}^{P}[\mathbf{a}_p(x)]_j,
\end{equation}
where $P$ denotes the number of spatial positions.
Our goal is to vary the target response $f_k(x)$ while minimizing changes to other SAE responses.

For each reference image generated by the pretrained model, we retain its initial noise $z_{\mathrm{ref}}$.
Starting from $z=z_{\mathrm{ref}}$, we explore alternative generations through Gaussian perturbations:
\begin{equation}
    z' = \sqrt{1-\rho^2}\,z + \rho\epsilon,
    \qquad \epsilon\sim\mathcal{N}(0,I),
\end{equation}
where $z$ is the current noise candidate and $\rho$ controls the perturbation strength.
Each proposed noise is passed through the frozen pretrained generator to produce a candidate image $x'=G_\theta(z')$.
Each search chain probabilistically accepts proposals based on target-response error and non-target SAE response drift to determine its next noise state.
All proposed images are retained in the population, regardless of acceptance; search and training parameters are listed in Appendix~\ref{app:search_training_parameters}.

Each candidate image $x_i$ is evaluated using the frozen vision encoder and SAE, yielding a population
\begin{equation}
    \mathcal{P}=\{(x_i,f_k(x_i))\}_{i=1}^{N}.
\end{equation}
The generated population contains both feature-related and unrelated visual variations, from which we aim to learn shared changes associated with the target SAE response.

\subsection{Learning Shared Visual Changes}
\label{sec:learning}

Next, to learn changes associated with the target SAE feature, we construct image pairs with substantially different feature responses but similar generative latents.
Specifically, we select pairs with sufficiently large response differences and minimal latent-space distance.
The detailed pairing procedure is provided in Appendix~\ref{app:pair_selection}.

We train a flow model conditioned on SAE responses using two complementary objectives: single-sample flow matching and paired velocity-difference learning (Fig.~\ref{fig:method_overview}(a)).
For a reference--feature pair, we freeze the pretrained generative backbone and jointly optimize rank-4 LoRA parameters $\psi$ and a response-conditioning module $E_\phi$ on its population.
The module normalizes the SAE response using training-set statistics and constructs four conditioning tokens using a two-layer SiLU MLP with learnable token offsets.
These tokens are appended to the fixed text-conditioning sequence; implementation details are given in Appendix~\ref{app:response_conditioning}.

We denote the resulting velocity predictor by $v_{\psi,\phi}(z_\sigma,\sigma,y)$, where $y$ is the unnormalized target SAE response.

\paragraph{Single-sample flow matching.}
For each population image $x_i$, let $h_i$ denote its clean generative latent and $y_i=f_k(x_i)$ its measured SAE response.
Following the flow matching formulation, we sample Gaussian noise $\epsilon$ and construct
\begin{equation}
    z_\sigma^{(i)}=(1-\sigma)h_i+\sigma\epsilon,
    \qquad \epsilon\sim\mathcal{N}(0,I).
\end{equation}
The model predicts the velocity $\epsilon-h_i$ conditioned on the corresponding SAE response:
\begin{equation}
    \mathcal{L}_{\mathrm{single}}
    =\mathbb{E}_{i,\sigma,\epsilon}
    \left[
    \operatorname{MSE}\left(
    v_{\psi,\phi}(z_\sigma^{(i)},\sigma,y_i),
    \epsilon-h_i
    \right)
    \right].
\end{equation}
This objective learns the relationship between individual images and their measured feature responses.

\paragraph{Learning velocity differences from image pairs.}
To explicitly learn how the velocity field changes with the SAE response, we use the selected image pairs $(x_a,x_b)$.
For each pair, we construct a shared noisy latent:
\begin{equation}
    z_\sigma^{(a,b)}
    =(1-\sigma)\frac{h_a+h_b}{2}+\sigma\epsilon.
\end{equation}
We evaluate the model at the same latent and noise level under two different response conditions, $y_a$ and $y_b$.
The predicted velocity difference is supervised by the difference between the corresponding clean latents:
\begin{equation}
\begin{aligned}
    \Delta v_{\psi,\phi}
    ={}&v_{\psi,\phi}(z_\sigma^{(a,b)},\sigma,y_b)\\
    &-v_{\psi,\phi}(z_\sigma^{(a,b)},\sigma,y_a).
\end{aligned}
\end{equation}
\begin{equation}
    \mathcal{L}_{\mathrm{pair}}
    =\mathbb{E}_{(a,b),\sigma,\epsilon}
    \left[
    \frac{
    \operatorname{MSE}(\Delta v_{\psi,\phi},h_a-h_b)
    }{
    \max\left(\operatorname{MSE}(h_a-h_b,0),\tau\right)
    }
    \right],
    \quad \tau=0.1.
\end{equation}
The target difference follows from
$(\epsilon-h_b)-(\epsilon-h_a)=h_a-h_b$.
By sharing the noisy input, this objective directly supervises the effect of changing the response condition on the predicted velocity.

The two objectives are jointly optimized:
\begin{equation}
    \mathcal{L}_{\mathrm{train}}
    =\lambda\mathcal{L}_{\mathrm{single}}
    +\mathcal{L}_{\mathrm{pair}}.
\end{equation}
Each of the 300 optimizer steps combines one uniformly sampled training image and one uniformly sampled training pair; MSE is averaged over all latent elements.

\subsection{Spatially Guided Trajectory Generation}
\label{sec:generation}

\paragraph{Guidance Using SAE Responses.}
Given a reference image $x_{\mathrm{ref}}$ with SAE response $r_{\mathrm{ref}}=f_k(x_{\mathrm{ref}})$, we aim to generate images with different target responses while preserving the reference content.
For a desired response $r$, we compute the difference between the conditional velocity predictions:
\begin{equation}
    \Delta v_r =
    v_{\psi,\phi}(z_\sigma,\sigma,r)
    -v_{\psi,\phi}(z_\sigma,\sigma,r_{\mathrm{ref}}).
\end{equation}
This difference captures how the predicted velocity changes when only the SAE response condition is modified.
We use this difference to guide the pretrained flow model toward the desired response.

\paragraph{Spatial Soft Mask.}
To preserve unrelated visual content, we restrict the guidance to regions associated with the target SAE feature.
We construct a spatial soft mask from the feature's activation maps in the reference image and a preliminary image generated at the endpoint response $r_{\mathrm{target}}$ without spatial masking.
The two activation maps are combined by taking their elementwise maximum, followed by normalization, resizing, smoothing, and dilation.
The resulting mask $M\in[0,1]^{S\times1}$,
where $S$ denotes the number of spatial latent
tokens, is shared across the entire trajectory.

We replay the frozen pretrained model from the
known initial noise $z_{\mathrm{ref}}$ to obtain
the reference denoising trajectory
$z_\sigma^{\mathrm{ref}}$.
The spatially guided velocity is defined as
\begin{equation}
\begin{aligned}
    \widetilde v
    ={}&(1-M)\odot v_0(z_\sigma^{\mathrm{ref}},\sigma)\\
    &+M\odot\left[
        v_0(z_\sigma,\sigma)+\gamma_\sigma\Delta v_r
    \right],
\end{aligned}
\label{eq:spatially-guided-velocity}
\end{equation}
where $v_0$ is the frozen pretrained velocity predictor and $\gamma_\sigma$ controls the guidance strength.
Outside the masked regions, the velocity follows the reference trajectory, while inside, it incorporates the correction for the requested SAE response.

\paragraph{Visual Trajectory Generation.}
We generate a visual trajectory by varying the requested SAE response:
\begin{equation}
    r_\alpha = r_{\mathrm{ref}} +
    \alpha(r_{\mathrm{target}}-r_{\mathrm{ref}}),
    \qquad \alpha\in[0,1].
\end{equation}

For each $\alpha$, we independently integrate the guided velocity in Eq.~\eqref{eq:spatially-guided-velocity} using Euler updates with $r=r_\alpha$, keeping the initial noise, text condition, and spatial mask fixed to obtain $x_\alpha$; sampling parameters are listed in Appendix~\ref{app:trajectory_sampling}.
Finally, we measure the actual SAE response $f_k(x_\alpha)$ using the frozen encoder and SAE, which may differ from the requested response $r_\alpha$.

%% file: sec/5_experiments.tex
\section{Experiments}
\begin{figure*}[t]
    \centering
    \includegraphics[width=\textwidth]{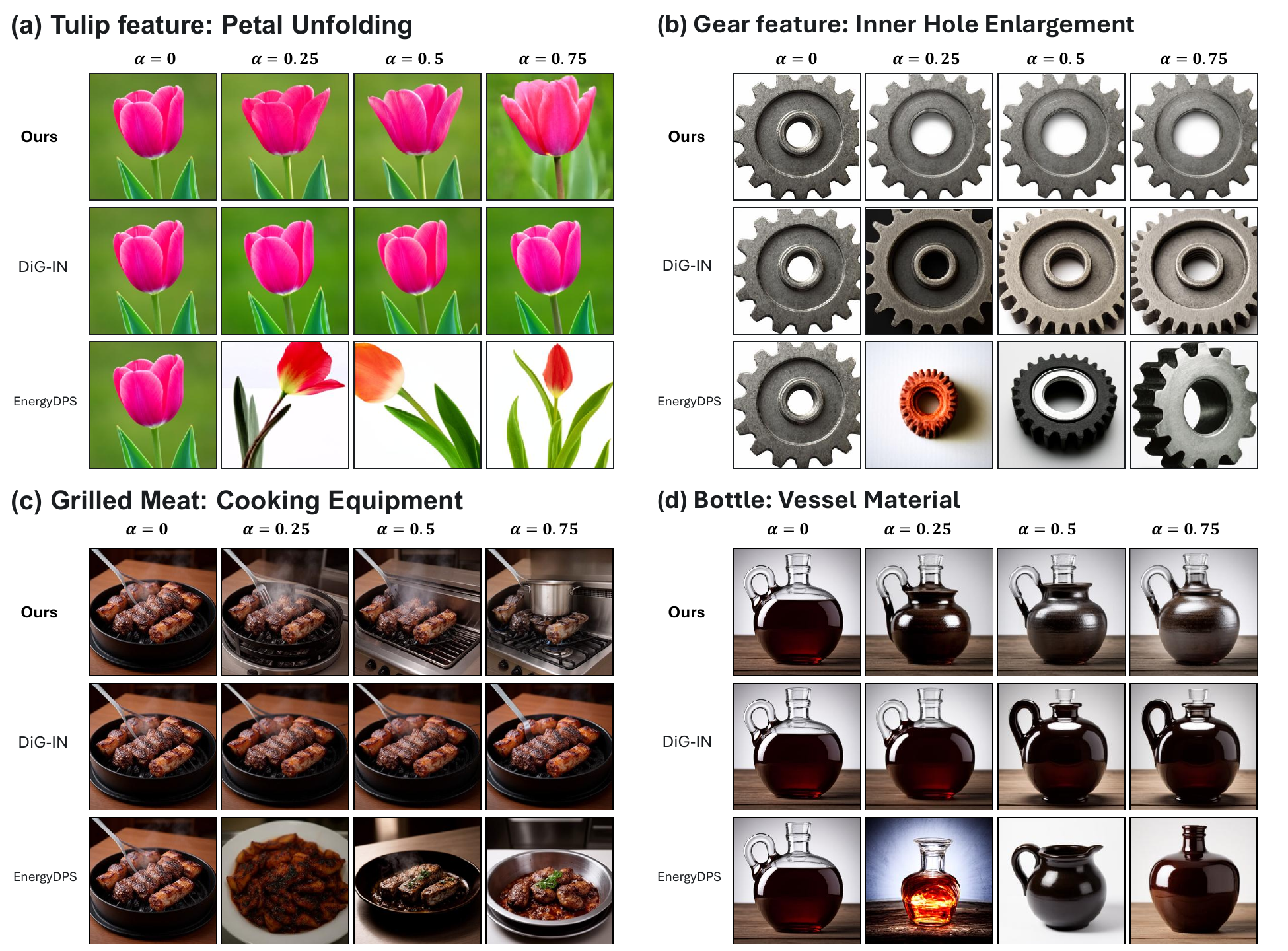}
    \caption{\textbf{Visual trajectory comparison.}
    Ours and task-adapted baselines use the same references and target SAE features.}
    \label{fig:main_comparison}
\end{figure*}
\label{sec:experiments}

We evaluate whether visual trajectories provide coherent SAE response control and interpretations that predict responses on independent images.
Using DiG-IN\cite{augustin2024digin} and EnergyDPS\cite{zhou2026energydps} as baselines, we also examine zero-shot transfer, applications to real photographs, and the contributions of the learning and spatial guidance components.

\begin{table*}[t]
\centering
\caption{\textbf{Trajectory quality and semantic interpretation.}
MP is VLM-judged monotonic progression; Strength and Uniformity measure change magnitude and regularity.
Coherence and Continuity use an independent VLM.
Ranking Accuracy is response-weighted concordance on real photographs (replication; 95\% CIs across 80 categories).
Higher is better throughout. Protocols: Secs.~\ref{sec:trajectory_results} and~\ref{sec:real_images}; difference CIs: Appendix~\ref{app:confidence_intervals}.}
\label{tab:overall_evaluation}
\small
\setlength{\tabcolsep}{4pt}
\renewcommand{\arraystretch}{1.15}
\begin{tabular*}{\textwidth}{@{\extracolsep{\fill}}lccccccc@{}}
\toprule
& \multicolumn{4}{c}{\textbf{Trajectory Quality (SlideBench~\cite{zarei2026slideredit++})}}
& \multicolumn{2}{c}{\textbf{VLM Assessment}}
& \multicolumn{1}{c}{\textbf{Real-Image Ranking}} \\
\cmidrule(lr){2-5}
\cmidrule(lr){6-7}
\cmidrule(l){8-8}
Method
& MP
& Strength
& Uniformity
& Overall
& Coherence
& Continuity
& \shortstack{Ranking Accuracy\\(95\% CI)} \\
\midrule
DiG-IN
& 0.4653 & 0.5808 & 0.5550 & 0.5101
& 2.583 & 2.875
& 58.1\% [51.6\%, 64.5\%] \\
EnergyDPS
& 0.4722 & 0.6604 & 0.6162 & 0.5442
& 2.292 & 1.583
& 60.3\% [52.7\%, 67.7\%] \\
\textbf{Ours}
& \textbf{0.5486}
& \textbf{0.6892}
& \textbf{0.6715}
& \textbf{0.6101}
& \textbf{3.210}
& \textbf{3.090}
& \textbf{70.1\%} [64.5\%, 76.0\%] \\
\bottomrule
\end{tabular*}
\end{table*}

\subsection{Experimental Setup}
\label{sec:experimental_setup}

\paragraph{Models and data.}
We use FLUX.2 [klein] 4B Base~\citep{bfl2026flux2klein} as the image generator and a frozen DINOv2 ViT-B/14 backbone with register tokens~\citep{oquab2023dinov2,darcet2023vitneedreg}, equipped with a pretrained SAE containing 24,576 features~\citep{stevens2025interpretable}.
All feature responses are measured using the frozen backbone and SAE.

Our main evaluation uses 160 generated reference instances spanning 80 ImageNet~\citep{deng2009imagenet} categories, with one SAE feature and two references selected per category.
Feature and reference selection is fixed before population search and LoRA training; the detailed protocol is provided in Appendix~\ref{app:feature_selection}.

We additionally evaluate 50 real-image references spanning 10 object categories from Oxford Flowers 102~\citep{nilsback2008flowers} and CUB-200-2011~\citep{wah2011cub}, with one target SAE feature and five references per category.
Populations are constructed by perturbing their VAE latents without initial-noise inversion, as detailed in Appendix~\ref{app:real_image_population}.

\paragraph{Baselines.}
We select DiG-IN~\citep{augustin2024digin} and EnergyDPS~\citep{zhou2026energydps} because both use model responses to guide natural image generation, with EnergyDPS directly addressing SAE feature visualization.
We adapt them to trajectory generation using the same target-response and non-target preservation objectives; implementation details and hyperparameter search ranges are provided in Appendix~\ref{app:baseline_adaptation}.
For semantic transfer, we also evaluate their original feature visualization settings.
Ablations examine our method without LoRA adaptation, spatial masking, or paired training objectives.
Generation time and FLOPs are reported in Appendix~\ref{app:computational_cost}.

\subsection{Controlled and Coherent Visual Trajectories}
\label{sec:trajectory_results}

\paragraph{Qualitative comparison.}

Fig.~\ref{fig:main_comparison} compares trajectories from the same references.
Our method produces coherent feature-related changes while preserving the surrounding visual context.
In contrast, the baselines often introduce unrelated changes in appearance, geometry, or background, or exhibit little visible change.

\paragraph{Trajectory quality and coherence.}
We evaluate monotonic progression, edit strength, and strength-weighted uniformity using SlideBench~\citep{zarei2026slideredit++}, and semantic coherence and adjacent-frame continuity through an automated blind assessment on a four-point scale (Appendix~\ref{app:coherence_prompt}).
Table~\ref{tab:overall_evaluation} shows the highest overall score for our method (0.6101 versus 0.5101 for DiG-IN and 0.5442 for EnergyDPS), with mean coherence and continuity scores of 3.21 and 3.09 across 80 categories.
Measured SAE responses also follow the requested responses, with a Spearman correlation of 0.859 (Appendix~\ref{app:response_fidelity}).

\subsection{Validating SAE Feature Semantics}
\label{sec:semantic_validation}

\paragraph{Independent semantic transfer.}
We next test whether the inferred semantics predict SAE responses on independently generated images.
A VLM extracts semantic descriptions from visual trajectories, conventional feature visualizations, or Top-k image sets ($k=5$) selected by SAE response from independently generated images and our search population.
Inspired by CoSy~\citep{kopf2024cosy}, our AutoBench protocol generates matched high- and low-attribute images from these descriptions and evaluates their responses using the frozen SAE.
Evaluation images are generated with Stable Diffusion 3.5 (SD3.5)~\citep{stabilityai2024sd35} rather than the trajectory generator to reduce the influence of shared generator priors.
The evaluation pipeline and prompts are detailed in Appendix~\ref{app:semantic_transfer}.

As shown in Table~\ref{tab:semantic_transfer},
our method achieves the highest mean AUROC (72.92\%)
and response difference ($+0.4770$).

\begin{table}[t]
\centering
\caption{\textbf{Independent semantic transfer.}
AUROC is in percent; $\Delta r$ is the mean response difference.
Higher is better. Full results with 95\% confidence intervals
are provided in Appendix~\ref{app:confidence_intervals}.}
\label{tab:semantic_transfer}
\small
\setlength{\tabcolsep}{5pt}
\begin{tabular}{lcc}
\toprule
Method & AUROC $\uparrow$ & $\Delta r$ $\uparrow$ \\
\midrule
\rowcolor[gray]{0.93}
\multicolumn{3}{l}{\textbf{Trajectory interpretation}} \\
\textbf{Ours} & \textbf{72.92} & \textbf{+0.4770} \\
DiG-IN & 58.85 & +0.1432 \\
EnergyDPS & 61.20 & $-0.0272$ \\
\addlinespace[3pt]
\rowcolor[gray]{0.93}
\multicolumn{3}{l}{\textbf{Conventional feature visualization}} \\
DiG-IN & 58.85 & +0.2135 \\
EnergyDPS & 59.72 & +0.1325 \\
\addlinespace[3pt]
\rowcolor[gray]{0.93}
\multicolumn{3}{l}{\textbf{Top-k image interpretation}} \\
Independent samples & 60.42 & +0.0461 \\
Population samples & 56.77 & +0.0230 \\
\bottomrule
\end{tabular}
\end{table}

Additional tests comparing target and unrelated semantic edits are reported in Appendix~\ref{app:non_target_edit}.

\begin{figure}[t]
    \centering
    \includegraphics[width=\columnwidth]{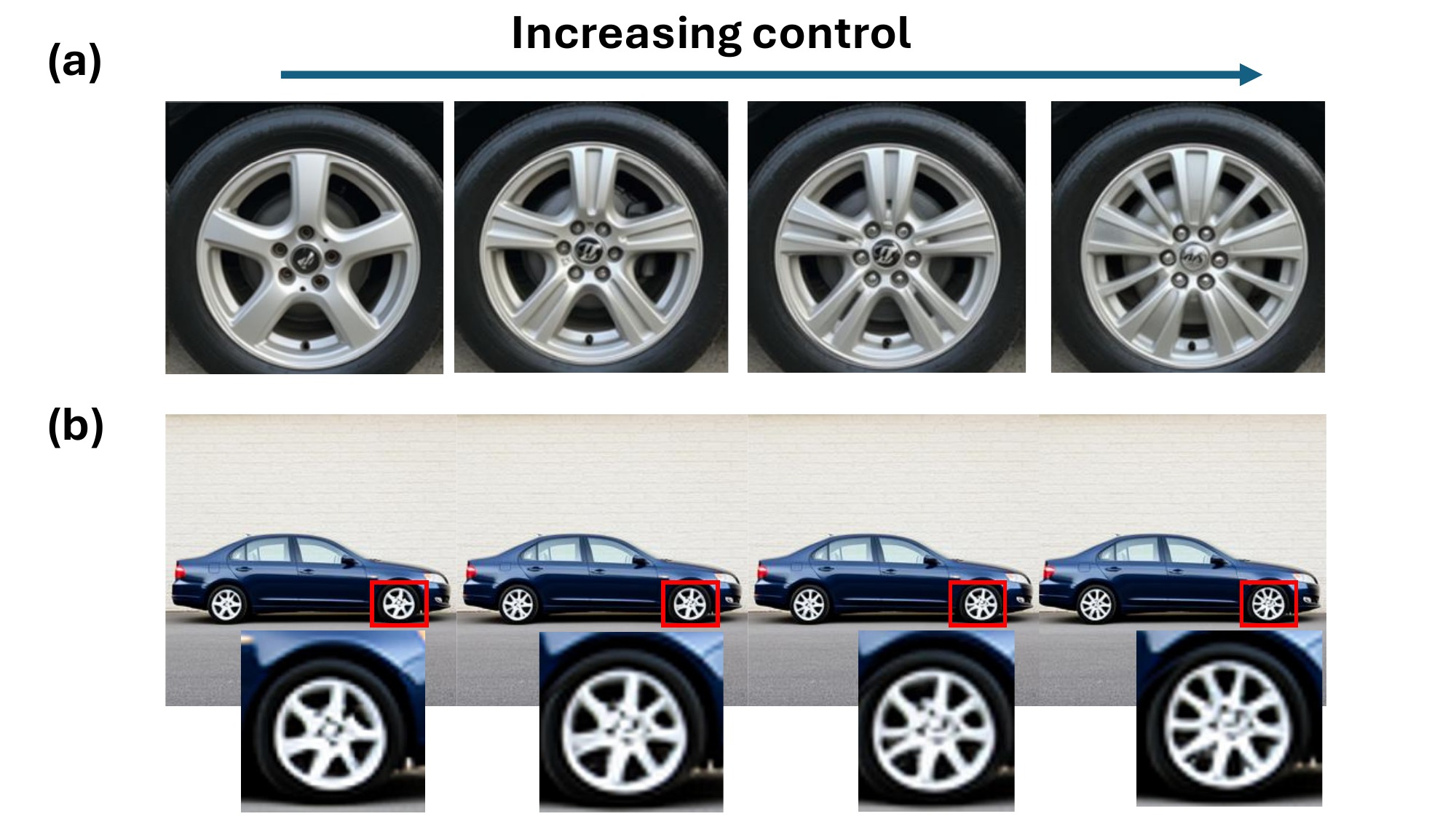}
    \caption{\textbf{Zero-shot transfer.}
    The same adapter controls (a) the training reference and (b) an unseen vehicle scene without retraining. Control increases rightward; insets enlarge marked wheels. Intermediate frames in (b) are selected for approximately uniform measured SAE responses.}
    \label{fig:zero_shot_transfer}
\end{figure}

\paragraph{Zero-shot transfer.}
We test whether the learned SAE response control transfers to unseen reference images without retraining.
We reuse an adapter learned from one reference on a different reference for the same SAE feature.
As shown in Table~\ref{tab:zero_shot_transfer}, the transferred model retains directional control, although response progress decreases relative to the original references.
Fig.~\ref{fig:zero_shot_transfer} compares control on the training reference (a) with zero-shot transfer of the same adapter to an unseen vehicle scene (b).

\begin{table}[t]
\centering
\caption{\textbf{Zero-shot transfer without retraining.}
Order is pairwise ordering agreement; Progress is achieved response change relative to the requested change.}
\label{tab:zero_shot_transfer}
\small
\setlength{\tabcolsep}{5pt}
\begin{tabular}{lcc}
\toprule
Metric & Training reference & Unseen reference \\
\midrule
Spearman $\uparrow$ & 0.859 & 0.614 \\
Order $\uparrow$ & 90.0\% & 78.3\% \\
Progress $\uparrow$ & 74.2\% & 47.2\% \\
\bottomrule
\end{tabular}
\end{table}

\subsection{Evaluation on Real Images}
\label{sec:real_images}

\begin{figure}[t]
    \centering
    \includegraphics[width=0.46\textwidth]{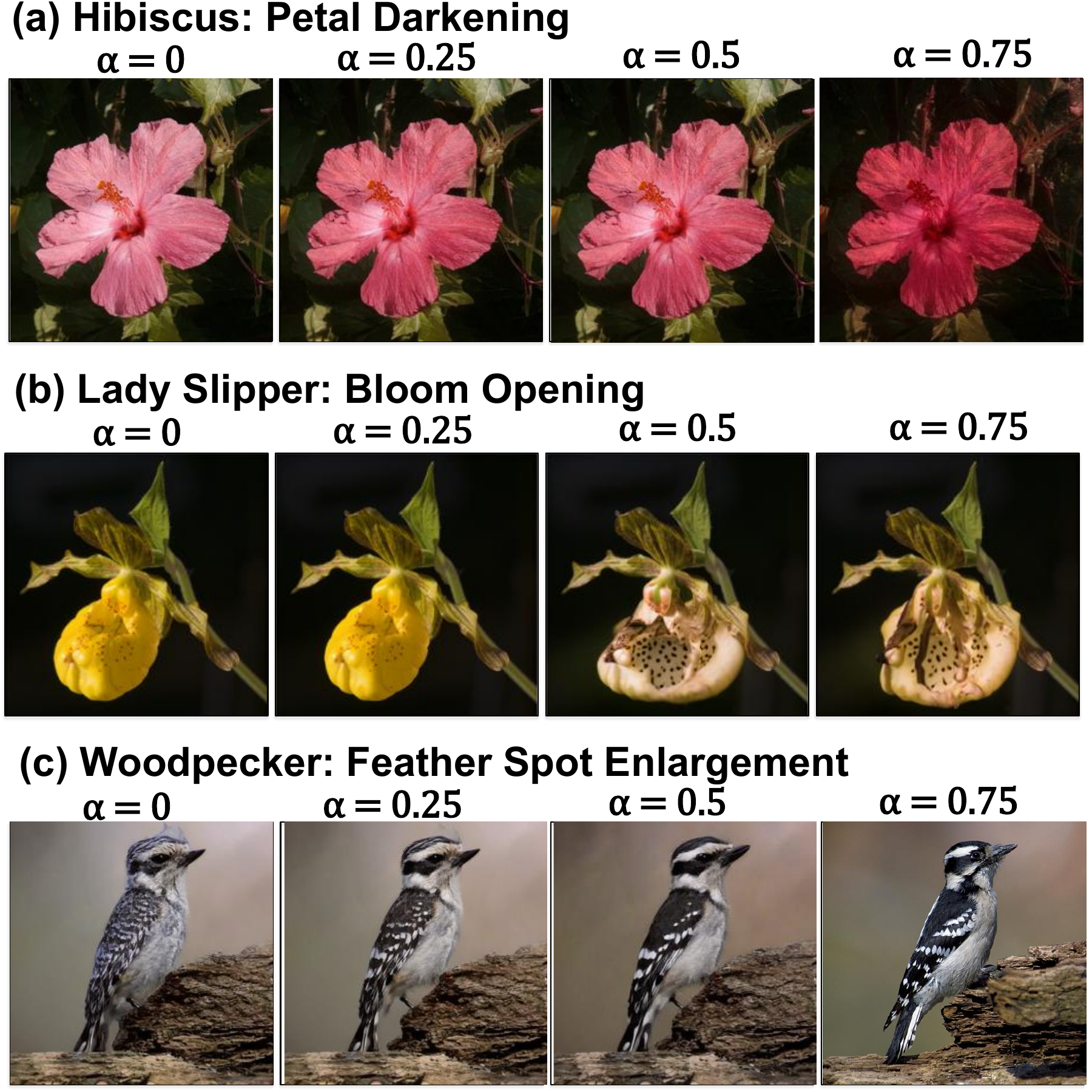}
    \caption{\textbf{Trajectories from real photographs.}
    Increasing response conditions $\alpha$ reveal (a) petal darkening, (b) flower opening, and (c) changes in feather spots.}
    \label{fig:real_images}
\end{figure}

\paragraph{Real-image trajectories.}
Fig.~\ref{fig:real_images} shows trajectories from real photographs in Oxford Flowers 102 and CUB-200-2011, chosen for their relatively simple compositions and clear semantic attributes.
Reference selection is detailed in Appendix~\ref{app:real_image_selection}; population construction uses noisy VAE latents without initial-noise inversion, as described in the experimental setup and Appendix~\ref{app:real_image_population}.

We use AutoBench to validate the semantics inferred from these trajectories starting from real photographs.
As shown in Table~\ref{tab:real_semantic_transfer}, our method achieves 71.63\% AUROC, compared with 69.53\% for DiG-IN and 58.88\% for EnergyDPS.
Although the AUROC improvement over DiG-IN is modest, our method achieves a larger mean response difference (+0.0790 versus +0.0293).

\begin{table}[t]
\centering

\caption{\textbf{Semantic transfer from real photographs.}
AutoBench evaluates interpretations from real-image trajectories. Narrow target response ranges yield small $\Delta r$ values. Higher is better.}

\label{tab:real_semantic_transfer}
\small
\setlength{\tabcolsep}{7pt}
\begin{tabular}{lcc}
\toprule
Method & AUROC $\uparrow$ & $\Delta r$ $\uparrow$ \\
\midrule
DiG-IN & 69.53\% & +0.0293 \\
EnergyDPS & 58.88\% & +0.0288 \\
\textbf{Ours} & \textbf{71.63\%} & \textbf{+0.0790} \\
\bottomrule
\end{tabular}
\end{table}

\paragraph{Semantic ranking on real photographs.}
Separately, we test whether semantics inferred from generated trajectories predict SAE responses on real ImageNet-1K photographs.
Using frozen SigLIP2, we rank photographs by their similarity to VLM-generated semantic descriptions and compare the predicted rankings with actual SAE responses.
As shown in Table~\ref{tab:overall_evaluation}, our method achieves 70.1\% weighted pairwise concordance, outperforming DiG-IN (58.1\%) and EnergyDPS (60.3\%) in an independent replication.
The evaluation protocol is detailed in Appendix~\ref{app:real_image_ranking}.

\subsection{Ablation Studies}
\label{sec:ablations}

\paragraph{Learning velocity differences from image pairs.}
The paired objective is essential for learning visual changes associated with SAE responses.
Without it, the generated trajectories largely fail to follow the requested SAE responses.
Spearman correlation between generated target response and requested response drops from 0.859 to 0.441, and the achieved response change decreases from 74.2\% to only 8.9\% of the requested magnitude.
This shows that single-sample flow matching alone is insufficient to establish reliable response control.
Paired-loss ablation results are provided in Appendix~\ref{app:ablation}.

\paragraph{LoRA and spatial masking.}
LoRA improves response control, while spatial masking suppresses unrelated feature changes.
We measure these effects using target-response error and non-target SAE drift, respectively.
Removing LoRA increases response error from 0.4492 to 0.5795.
Removing the mask increases non-target drift from 0.1711 to 0.3951, even though the endpoint response exceeds the requested change.
This indicates that stronger activation changes do not necessarily imply better preservation of unrelated features.

%% file: sec/6_conclusion.tex
\section{Limitations and Future Work}
\label{sec:limitations}

Our method relies on the pretrained generator to produce
meaningful populations with sufficient SAE response variation.
Patterns poorly represented by the generator or attributes
that vary together can limit the learned interpretations.
Preserving the reference context also introduces a tradeoff:
as discussed in Feature Accentuation~\cite{hamblin2024accentuation}, revealing some feature
behaviors may require larger changes to the original image.
Our spatial mask may restrict such changes, particularly
for features sensitive to object position or scene layout.

Our automated evaluations depend partly on VLM descriptions
and image--text similarity models, so their scores reflect
both the visualizations and the models used to interpret them.
We complement these assessments with direct SAE response
measurements and validation on independent images.

These limitations motivate two directions for future work.
One is to learn reusable feature controllers from populations
spanning multiple references, extending the transfer explored here.
Another is to guide population construction toward broader
response coverage while reducing unrelated variation.
Such populations could help distinguish attributes
that otherwise change together and provide richer evidence
for feature interpretation.

\section{Conclusion}
\label{sec:conclusion}

We presented a method for interpreting SAE features through
natural visual trajectories.
By learning from populations of generated images, our method
produces gradual visual changes associated with requested
SAE responses while preserving the reference context.
Evaluations on independently generated images and real
photographs show that the resulting interpretations predict
feature responses beyond the visualization examples.
These results support visual trajectories as a
useful complement to conventional feature visualization
for understanding SAE features.

%% file: sec/X_suppl.tex
\clearpage
\setcounter{page}{1}
\maketitlesupplementary
\appendix

\section{Model and Response Encoder Configuration}
\label{app:response_conditioning}

\paragraph{Response conditioning.}
In the reference-specific population-training implementation, each reference--feature pair has an independently initialized adapter and conditioning module.
For responses $y_i$ across all 48 population images, we compute their mean $\mu$ and population standard deviation $s$ (with divisor 48).
The module receives $u_y=[(y-\mu)/\max(s,0.05),\,1]$ and constructs
\begin{equation}
    T_y=P+\eta\,\operatorname{reshape}_{4\times d_c}
    \bigl(\operatorname{MLP}(u_y)\bigr),
\end{equation}
where the MLP has dimensions $2\rightarrow256\rightarrow4d_c$ with SiLU between its linear layers, and $d_c=7680$ is the text-conditioning dimension.
The fixed scalar $\eta$ is the standard deviation of the original text-conditioning embedding tensor, and $P\in\mathbb{R}^{4\times d_c}$ is a learnable, zero-initialized token offset.
The final MLP layer has zero bias and weights initialized from $\mathcal{N}(0,0.001^2)$; the first layer uses the PyTorch linear-layer default initialization.
We concatenate $T_y$ after the original text embeddings and recompute text token IDs using the pipeline's text-ID preparation routine.
The parameters $\phi$ include both the MLP and $P$; the response statistics are stored and reused at inference.

\paragraph{LoRA.}
We adapt linear layers whose names end in \texttt{attn.to\_q}, \texttt{attn.to\_k}, \texttt{attn.to\_v}, \texttt{attn.to\_out.0}, \texttt{attn.to\_out}, or \texttt{attn.to\_qkv\_mlp\_proj}.
For an adapted layer, the output is $Wx+b+BAx$, with rank 4, $A_{ij}\sim\mathcal{N}(0,0.01^2)$, and $B=0$ at initialization.
No additional LoRA scaling factor is applied, and the original model parameters remain frozen.

\section{Search and Training Parameters}
\label{app:search_training_parameters}

For population search, we use four Gaussian perturbation strengths, $\rho\in\{0.35, 0.55, 0.75, 0.95\}$, with smaller values retaining more of the current noise state and larger values giving more weight to the newly sampled Gaussian noise.

We run four search chains for 12 rounds, producing 48 candidate images per reference.
All chains are initialized with the reference image's original generation noise.
At each round, each chain proposes one perturbed noise state.
The four perturbation strengths are assigned cyclically across chains and rounds, with $\rho_{t,c}=\rho_{\mathrm{list}}[(t+c)\bmod 4]$.
The inverse temperature $\beta$ increases linearly from 0.2 to 12.0 over the 12 rounds.
A proposal is accepted with probability $\min\{1,\exp[-\beta(E_{\mathrm{new}}-E_{\mathrm{current}})]\}$.
Acceptance determines the chain's next noise state; all 48 proposals, including rejected proposals, are retained for training.

The search energy combines normalized target-response error and non-target response drift:
\begin{equation}
\begin{aligned}
E(x) ={}& \left(\frac{f_k(x)-r_{\mathrm{target}}}{s}\right)^2 \\
&+0.15\,
\frac{\|\mathbf{f}_{\neg k}(x)-\mathbf{f}_{\neg k}(x_{\mathrm{ref}})\|_2^2}
{\max(\|\mathbf{f}_{\neg k}(x_{\mathrm{ref}})\|_2^2,10^{-6})},
\end{aligned}
\end{equation}
where $\mathbf{f}_{\neg k}$ contains all non-target SAE responses and
\begin{equation}
s=\max\!\left(|f_k(x_{\mathrm{ref}})-r_{\mathrm{target}}|,\;0.05\right).
\end{equation}

Table~\ref{tab:search_training_parameters} summarizes the configuration used for 300-step adapter training.
We sort the 48 proposals by increasing target SAE response, breaking ties by proposal index.
All 48 proposals are used for training.

\begin{table*}[t]
\centering
\caption{Adapter-training parameters. One optimizer step accumulates the single-sample and paired loss gradients before one parameter update.}
\label{tab:search_training_parameters}
\small
\setlength{\tabcolsep}{6pt}
\begin{tabular}{ll}
\toprule
Parameter & Setting \\
\midrule
Optimizer steps & 300 \\
Samples per optimizer step & One training image and one selected pair, sampled uniformly \\
Single-sample / paired loss weights & $\lambda=0.2$ / $1.0$ \\
Single-sample noise level & $\sigma\sim\mathcal{U}(0.5,1.0)$ \\
Paired noise level & $\sigma\sim\mathcal{U}(0.8,0.98)$, independently sampled \\
Optimizer / weight decay & AdamW / 0.01 \\
LoRA learning rate & $10^{-4}$ \\
Conditioning-module learning rate & $10^{-3}$ \\
Gradient clipping & Global gradient norm capped at 1 \\
\bottomrule
\end{tabular}
\end{table*}

\section{Pair Selection Details}
\label{app:pair_selection}

For each population, we construct training pairs with large target SAE response differences and small distances in the generative latent space.
Let $\mathcal{P}=\{(x_i,r_i)\}_{i=1}^{48}$ contain all 48 images in the reference-specific population, where $r_i=f_k(x_i)$ and $h_i$ is the clean generative latent of image $x_i$.

We first compute the interquartile range of target responses:
\begin{equation}
    \Delta = Q_{75}(\{r_i\}) - Q_{25}(\{r_i\}).
\end{equation}
For each anchor image $x_i$, we require a response difference of at least $\Delta$.
If this threshold cannot be reached, we instead use the maximum available difference:
\begin{equation}
    \tau_i = \min\left(\Delta,\max_{j\neq i}|r_i-r_j|\right).
\end{equation}

Among candidates satisfying this threshold, we select the one with the smallest latent mean squared distance:
\begin{equation}
    j^* = \arg\min_{\substack{j\neq i\\|r_i-r_j|\geq\tau_i}}
    \frac{1}{D}\|h_i-h_j\|_2^2,
\end{equation}
where $D$ is the latent dimensionality.
The resulting pairs $(x_i,x_{j^*})$ are used for paired learning.
All 48 images are eligible as both anchors and matching candidates and are used for single-sample flow matching.

\paragraph{Interpretation of the paired objective.}
The paired target in Eq.~(11) is motivated by the difference between the individual flow-matching targets for the two samples under shared Gaussian noise.
Because both conditional predictions are evaluated at the same noised midpoint latent, this difference serves as an auxiliary contrastive constraint at that shared state.
We apply the paired objective at high noise levels ($\sigma\in[0.8,0.98]$) to encourage response-dependent velocity differences.
The single-sample flow-matching loss provides the standard velocity supervision.

\section{Trajectory Sampling Parameters}
\label{app:trajectory_sampling}

We use Euler sampling with 50 steps and a text CFG scale of 4.
The response-difference guidance gain is 1.5; the endpoint mask is computed from a preliminary image generated at $r_{\mathrm{target}}$ with gain 1.0 and reused across all trajectory frames. 

\section{Vision Encoder and SAE Configuration}
\label{app:vision_sae_configuration}

Table~\ref{tab:vision_sae_configuration} specifies the frozen vision encoder, SAE, and input preprocessing used to measure feature responses.

\begin{table}[t]
\centering
\caption{Vision encoder and SAE configuration. The SAE checkpoint is \texttt{osunlp/SAE\_DINOv2\_24K\_ViT-B-14\_IN1K}; exact versions and preprocessing constants are supplied with the code.}
\label{tab:vision_sae_configuration}
\small
\setlength{\tabcolsep}{4pt}
\begin{tabular}{lp{0.53\columnwidth}}
\toprule
Component & Setting \\
\midrule
Vision encoder & DINOv2 ViT-B/14 with 4 registers \\
Feature layer & Block 11 (index 10), before final LayerNorm \\
Spatial tokens & Patch tokens only; CLS and registers excluded \\
SAE & 768-dimensional input; 24,576 ReLU features \\
Image preprocessing & Resize to $256\times256$, center crop to $224\times224$, ImageNet normalization \\
SAE input & Fixed feature mean/scale normalization and decoder-bias centering \\
\bottomrule
\end{tabular}
\end{table}

\section{Feature and Reference Selection}
\label{app:feature_selection}

\paragraph{Category sampling.}
We randomly select 80 ImageNet category names as generation contexts and fix their order before evaluation.
For each category, we generate 24 images using the prompt \texttt{a realistic photograph of \{category name\}} and a fixed random seed list.
The first 16 images are used for feature selection, while the remaining eight are reserved for reference selection.
Category names serve only as generation contexts and are not treated as semantic labels for SAE features.

\paragraph{Feature selection.}
For each generated image, we compute the spatially averaged ReLU activation of all 24,576 SAE features.
For each category $c$ and feature $k$, we calculate the 10th and 90th percentiles of its responses across the first 16 images:
\begin{equation}
\ell_{c,k}=Q_{10}(\{f_k(x_{c,i})\}_{i=1}^{16}),
\quad
u_{c,k}=Q_{90}(\{f_k(x_{c,i})\}_{i=1}^{16}).
\end{equation}

We retain features satisfying
$u_{c,k}-\ell_{c,k}\geq 0.15$ and
$u_{c,k}\geq 0.2$.
Among eligible features, we select the one with the highest response-contrast score:
\begin{equation}
s_{c,k}=
\frac{u_{c,k}-\ell_{c,k}}
{u_{c,k}+\ell_{c,k}+0.1}
\,\sqrt{u_{c,k}}.
\end{equation}
This score favors features with both substantial response variation and sufficiently strong activation.
Ties are resolved by selecting the smaller feature ID.

\paragraph{Reference selection.}
For each selected feature, we choose two images from the remaining eight candidates whose responses are closest to the lower response endpoint $\ell_{c,k}$.
This yields 160 reference instances across 80 categories.
All categories, features, and references are fixed before population search and LoRA training.
No selection is based on the resulting trajectory quality or semantic evaluation scores.

\section{Task-Adapted Baselines}
\label{app:baseline_adaptation}

\paragraph{Common SAE objective.}
We adapt DiG-IN and EnergyDPS to generate visual trajectories using the same target SAE response levels.
Given the reference image $x_{\mathrm{ref}}$, the target feature $k$, and the requested response $r$, both baselines use the normalized SAE objective
\begin{equation}
\label{eq:normalized_sae_objective}
\begin{aligned}
\mathcal{L}_{\mathrm{SAE}}(x;r)
&=\mathcal{L}_{\mathrm{target}}(x;r)+\mathcal{L}_{\mathrm{keep}}(x),\\
\mathcal{L}_{\mathrm{target}}(x;r)
&=\frac{(f_k(x)-r)^2}
{\max\bigl((f_k(x_{\mathrm{ref}})-r)^2,\,10^{-12}\bigr)},\\
\mathcal{L}_{\mathrm{keep}}(x)
&=\frac{\|\mathbf{f}_{\neg k}(x)-\mathbf{f}_{\neg k}(x_{\mathrm{ref}})\|_2^2}
{\max\bigl(\|\mathbf{f}_{\neg k}(x_{\mathrm{ref}})\|_2^2,\,10^{-12}\bigr)},
\end{aligned}
\end{equation}
where $\mathbf{f}_{\neg k}$ denotes all non-target SAE responses.
The target term penalizes deviation from the requested response. The preservation term penalizes the normalized squared distance to the reference image in the non-target SAE feature space.
For the frozen synthetic AutoBench trajectories, both baselines run only at interpolation fractions $0.25$, $0.5$, $0.75$, and $1.0$ between the selected low and high responses.
Both baselines use the same objective, with their original optimization or sampling mechanisms preserved. Numbers of epochs and steps are not changed.

\paragraph{DiG-IN.}
We adapt DiG-IN~\citep{augustin2024digin} by optimizing the generative noise and conditioning embeddings through the diffusion process to minimize $\mathcal{L}_{\mathrm{SAE}}$.
The pretrained generator remains frozen.
We use the same target response levels for trajectory construction as in our method.

\paragraph{EnergyDPS.}
We adapt EnergyDPS~\citep{zhou2026energydps} using the same normalized SAE loss as DiG-IN, while retaining its energy-guided sampling procedure.
This loss guides the reverse diffusion process toward the requested target response while preserving non-target SAE features.

\paragraph{Hyperparameter tuning.}
We tune both baselines for the adapted trajectory task.
For DiG-IN, we search embedding learning rates over
$\{0.001,0.003,0.005,0.01,0.05\}$,
with the noise learning rate set to one-tenth of the embedding learning rate.
We select $0.003$ and $0.0003$, respectively.
For EnergyDPS, we search guidance strengths over
$\{1,5,10,20,100\}$ and select $10$.

\section{Real-Image Feature and Reference Selection}
\label{app:real_image_selection}

We select real-image references from Oxford Flowers 102 and CUB-200-2011 using a protocol similar to Appendix~\ref{app:feature_selection}.
We first randomly sample object categories and identify SAE features with sufficiently sparse and strong activations.
For each selected feature, we sample candidate images and choose low-response references based on their measured SAE activations.
This yields 50 real-image references spanning 10 object categories, with one target SAE feature and five references per category.

All selections are completed before population search and LoRA training, without considering the resulting trajectory quality.

\section{Real-Image Population Construction}
\label{app:real_image_population}

Unlike diffusion-generated references, real photographs do not have known initial noise.
To construct populations without inversion, we first encode each real reference image $x_{\mathrm{ref}}$ into a clean VAE latent:
\begin{equation}
    h_{\mathrm{ref}} =
    E_{\mathrm{VAE}}(x_{\mathrm{ref}}).
\end{equation}

We then add Gaussian noise to the clean latent:
\begin{equation}
    z_\sigma =
    (1-\sigma)h_{\mathrm{ref}}+\sigma\epsilon,
    \qquad
    \epsilon\sim\mathcal{N}(0,I),
\end{equation}
where $\sigma$ controls the noise level. In all real image experiments, $\sigma$ is set as 0.9.
The noisy latent is denoised from $\sigma=0.9$ to $0$ using 50 Euler steps with text CFG scale 1 to obtain a candidate image.
By sampling different noise realizations, we construct a local population around the real reference.

We measure the target SAE responses of all generated candidates using the frozen DINOv2 backbone and SAE.
The resulting population is used for the same response-contrastive pair selection and LoRA training procedure described in Sec.~\ref{sec:learning}.

For real-image editing, the original photograph serves as the reference image, and its measured SAE response defines $r_{\mathrm{ref}}$.
For trajectory generation, we obtain a reference denoising trajectory from the noisy VAE latent using the frozen generator.
This trajectory provides spatial preservation guidance, while the learned model conditioned on SAE responses controls the target SAE response as described in Sec.~\ref{sec:generation}.

This procedure avoids initial-noise inversion but remains dependent on the pretrained generator's ability to produce meaningful local variations around the real reference image.
Complex scenes or insufficient target-response variation can therefore lead to unsuccessful trajectories.

\section{SAE Response Fidelity}
\label{app:response_fidelity}

We evaluate how accurately the generated trajectories follow the requested SAE responses.
All responses are measured using the frozen DINOv2 backbone and SAE.

We report Spearman rank correlation, pairwise ordering agreement (Order), and endpoint response progress (Progress).
Spearman measures the rank correlation between requested and measured responses.
Order measures the fraction of frame pairs whose measured responses follow the requested ordering.
Progress measures the achieved endpoint response change relative to the requested change.

We also report mean absolute error (MAE) between requested and measured responses across all five trajectory frames.

\begin{table}[t]
\centering
\caption{SAE response fidelity under the self-reference setting. MAE is lower-is-better, while Spearman, Order, and Progress are higher-is-better.}
\label{tab:response_fidelity}
\small
\setlength{\tabcolsep}{6pt}
\begin{tabular}{lc}
\toprule
Metric & Ours \\
\midrule
Spearman $\uparrow$ & 0.859 \\
Order $\uparrow$ & 90.0\% \\
Progress $\uparrow$ & 74.2\% \\
MAE $\downarrow$ & 0.298 \\
\bottomrule
\end{tabular}
\end{table}

The high Spearman correlation and ordering agreement indicate that measured SAE responses generally follow the requested progression.

\section{Perceptual Trajectory Diagnostics}
\label{app:perceptual_diagnostics}

\paragraph{SlideBench editing instructions.}
For each category, we rank an independent set of images generated by the base FLUX model by their response to the category's preselected SAE feature.
Given only the four lowest- and four highest-response images, a VLM writes one editing instruction describing the visible change from the low-response group to the high-response group.
We use this same instruction to evaluate all methods for that category.

We evaluate adjacent-frame uniformity using frozen DINO
and CLIP embeddings, as reported in Table~\ref{tab:perceptual_uniformity}.

For each representation $\phi$, we compute
$U^\phi=\exp[-\operatorname{std}(d^\phi)]$,
where $d^\phi$ denotes the cosine distances between
consecutive frames.
Unlike SlideBench's weighted uniformity, this metric
does not incorporate editing strength.

\begin{table}[t]
\centering
\caption{Unweighted perceptual uniformity on 80 categories
and 160 references. Higher is better.
All methods use the original five-frame trajectories.}
\label{tab:perceptual_uniformity}
\small
\begin{tabular}{lcc}
\toprule
Method & DINO $\uparrow$ & CLIP $\uparrow$ \\
\midrule
DiG-IN & 0.9450 & 0.9737 \\
EnergyDPS & 0.8517 & 0.9325 \\
\textbf{Ours} & \textbf{0.9602} & \textbf{0.9843} \\
\bottomrule
\end{tabular}
\end{table}

Our method achieves the highest uniformity in both
embedding spaces. These results measure the regularity
of perceptual changes rather than semantic correctness.

\section{Semantic Transfer Evaluation}
\label{app:semantic_transfer}

\begin{figure*}[t]
    \centering
    \includegraphics[width=0.85\textwidth]{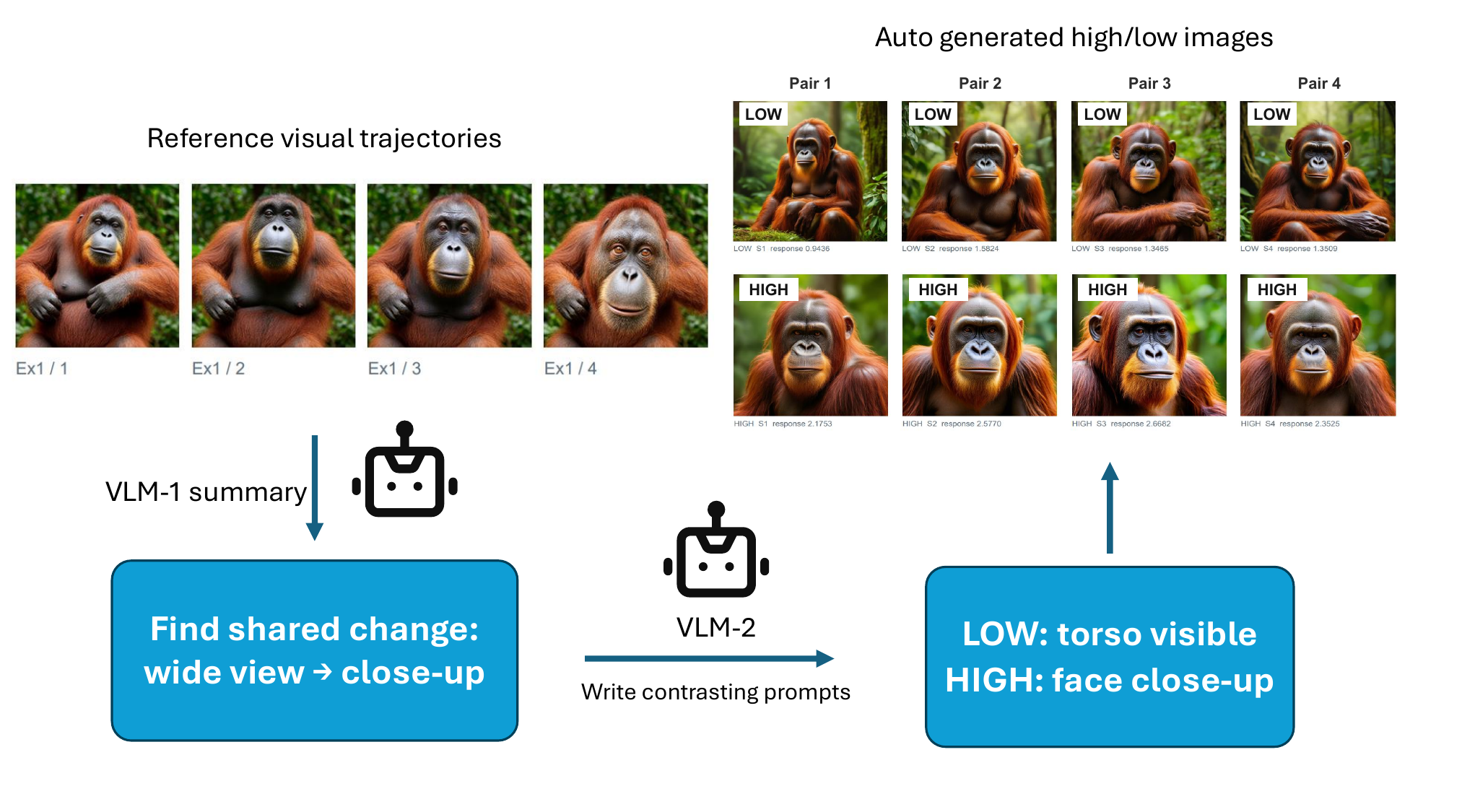}
    \caption{\textbf{AutoBench semantic transfer evaluation.}
    The first VLM identifies shared semantic changes
    from visual trajectories.
    The second VLM converts the interpretation into
    contrasting low- and high-attribute prompts.
    Independently generated images are then evaluated
    using the frozen SAE.}
    \label{fig:autobench}
\end{figure*}

\paragraph{Evaluation pipeline.}
Following the generative evaluation principle of
CoSy~\citep{kopf2024cosy}, we evaluate whether
inferred SAE feature semantics predict responses
on independently generated images.
Our AutoBench protocol consists of two VLM stages
followed by independent image generation and
SAE response measurement, as illustrated in
Fig.~\ref{fig:autobench}.

\paragraph{Semantic interpretation.}
We use GPT-5.6-Luna with low reasoning effort
to extract semantic descriptions.
For trajectory-based methods, the VLM examines
the ordered visual trajectories and identifies
the common semantic changes associated with
increasing SAE responses.
For conventional feature visualization, the VLM
instead examines five independently generated
activation-maximizing images and identifies
their shared visual attributes.
The interpretation instructions are adapted
to the respective visualization formats.

\noindent\textbf{Semantic interpretation from trajectories.}
{\footnotesize
\begin{verbatim}
Interpret ONLY the five attached images. Image
1 is the original source image. Images 2–5 are
four ordered intervention frames from that
source, from Stage 1 (LOW) to Stage 4 (HIGH),
for the same anonymous SAE target. No feature
IDs, activations, original prompts, method
identities or evaluation results are supplied.

Inspect every image: object identity/parts,
proportions, count, arrangement, pose, framing,
material, color, texture, background, lighting
and artifacts. Identify the best-supported
visible attribute that changes from LOW to
HIGH. Use the original image as a reference and
the intermediate frames to check the contrast.
Distinguish category/background confounds,
inconsistencies and uncertainty. Do not invent
fine-grained specificity when only a category
is supported.

Give a concise feature hypothesis. In
limitations, note any uncertainty about the
LOW-to-HIGH contrast.

Return only JSON with these fields:
per_image_observations (five strings in
attached order), shared_attribute (the
attribute that changes, with its LOW and HIGH
states), inconsistencies, explanation,
limitations, confidence (low/medium/high).
\end{verbatim}
}

\noindent\textbf{Semantic interpretation from feature visualizations.}
{\footnotesize
\begin{verbatim}
Interpret ONLY the five attached images. They
are unordered final outputs from five
independent seeds, each optimized to maximize
the same anonymous SAE target. No feature IDs,
activations, original prompts, method
identities or evaluation results are supplied.

Inspect every image: object identity/parts,
proportions, count, arrangement, pose, framing,
material, color, texture, background, lighting
and artifacts. Identify the most consistent
visible attribute; distinguish
category/background confounds, inconsistencies
and uncertainty. Do not invent fine-grained
specificity when only a category is supported.

Give a concise feature hypothesis. In
limitations, acknowledge that LOW is an
unobserved counterfactual.

Return only JSON with these fields:
per_image_observations (five strings in
attached order), shared_attribute,
inconsistencies, explanation, limitations,
confidence (low/medium/high).
\end{verbatim}
}

\paragraph{Contrastive prompt generation.}
A second VLM stage converts the semantic
interpretation into two contrasting prompts
representing low- and high-attribute conditions.
The prompts aim to preserve the same object
and visual context while changing the identified
attribute.
For example, a feature associated with facial
prominence may produce a wider portrait as
the low-attribute condition and a facial close-up
as the high-attribute condition.

Both input formats use the following template to generate the contrastive prompts.

\noindent\textbf{Shared prompt generation template.}
{\footnotesize
\begin{verbatim}
Use the required subject category and the
visual feature interpretation JSON below.

Write exactly two complete English 
text-to-image prompts. Start both prompts 
with the following prefix:
Generate a realistic photograph of [category].
Replace category with the required 
subject category and keep the square 
brackets. Use the exact required subject
category in both LOW and HIGH prompts, 
preserving subject identity and subtype. 
HIGH should depict the best-supported visual
attribute, while LOW should depict its
plausible absence or opposite. Do not introduce
category changes or unsupported semantic
distinctions. If no meaningful within-category
contrast is supported, return identical
prompts.

Use parallel, standalone descriptions. Put the
distinguishing attribute early. Return only
JSON with a single field, prompts, containing
exactly two entries in this order:
{
  "prompts": [
    {
      "level": "low",
      "prompt_en": "..."
    },
    {
      "level": "high",
      "prompt_en": "..."
    }
  ]
}

Required subject category and visual feature
interpretation:
\end{verbatim}
}

\paragraph{Independent validation.}
For each semantic interpretation, we use SD3.5~\citep{stabilityai2024sd35} to generate four matched image pairs (eight images total). Each of four random seeds is used to generate one image from the high-attribute prompt and one from the low-attribute prompt.
Using a different generator from the trajectory generator reduces the influence of shared generator priors.
We measure the target feature responses using
the original frozen DINOv2 backbone and SAE.
The same generation and evaluation procedure
is applied to all methods.

For each semantic interpretation, we compute AUROC by treating the high- and
low-attribute image groups as positive and
negative examples, respectively, using their
measured SAE responses as scores. We then average the rounded AUROC values across interpretations.
We additionally report the mean response difference:
\begin{equation}
\Delta r =
\frac{1}{M}\sum_{i=1}^{M}
\left[
f_k(x_i^{\mathrm{high}})
-
f_k(x_i^{\mathrm{low}})
\right],
\end{equation}
where $M$ is the number of matched image pairs.
Higher AUROC and positive response differences
indicate that the inferred semantic attribute
predicts stronger target SAE activation.

\section{Automated Trajectory Evaluation}
\label{app:coherence_prompt}

\paragraph{Evaluation protocol.}
We conduct an automated blind assessment using five-frame trajectories from our method, DiG-IN, and EnergyDPS.
Method identities are hidden from the evaluator.
Each trajectory is rated on a four-point scale.
We repeat the evaluation with the presentation order exchanged and average the scores across evaluations.

\paragraph{Semantic coherence.}
We use the following prompt:

{\footnotesize
\begin{verbatim}
You are a visual trajectory evaluator.
The image shows five frames from left to right.
Rate the semantic progression:
1 = no clear change or incoherent changes;
2 = weak or inconsistent progression;
3 = coherent progression;
4 = clear, coherent progression.
Return exactly two lines:
change: <short description under 20 words>
score: <1-4 integer>
\end{verbatim}
}

\paragraph{Gradual progression.}
We use the following prompt:

{\footnotesize
\begin{verbatim}
You are a visual trajectory evaluator.
The image shows five frames from left to right.
Rate how clearly they show a gradual,
consistent semantic progression:
1 = no visible change or unrelated changes;
2 = frequent jumps or back-and-forth reversals;
3 = gradual and consistent progression;
4 = clear, gradual and consistent progression
throughout.
Return exactly two lines:
change: <short description under 20 words>
score: <1-4 integer>
\end{verbatim}
}

\section{Sensitivity to Non-Target Changes}
\label{app:non_target_edit}

\begin{figure}[t]
    \centering
    \includegraphics[width=\columnwidth]{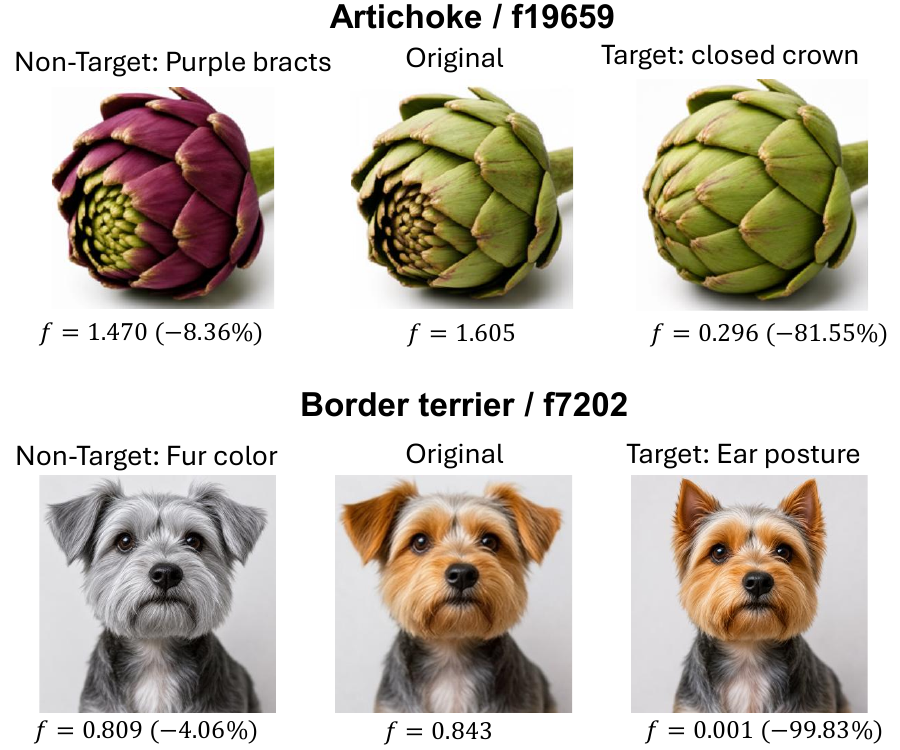}
    \caption{\textbf{Sensitivity to target and non-target changes.}
    Targeted edits substantially change SAE responses, while unrelated edits have smaller effects.}
    \label{fig:non_target_edit}
\end{figure}

\paragraph{Sensitivity to unrelated semantic changes.}
We complement semantic transfer by testing whether SAE features remain stable when unrelated visual attributes are edited.
Across 80 categories, the mean absolute percentage change in SAE response was 48.82\% for target edits and 10.76\% for non-target edits (Table~\ref{tab:non_target_edit}).
Fig.~\ref{fig:non_target_edit} further illustrates how targeted semantic changes produce substantially larger response differences than unrelated edits.

\paragraph{Evaluation protocol.}
We examine whether the identified SAE features respond specifically to their inferred semantic attributes.
We evaluate the 80 categories and associated SAE features.
For each feature, we select a source image from the native image bank after excluding the reference images used to produce the interpretation.
Target and non-target edits start from the same source image.
Target edits modify the identified attribute, while non-target edits modify an attribute hypothesized to be unrelated.
We measure the percentage change in SAE response relative to the original image:
\begin{equation}
\Delta f_k(x,x') =
\frac{f_k(x')-f_k(x)}{f_k(x)}\times 100\%.
\end{equation}

\paragraph{Results.}
Table~\ref{tab:non_target_edit} presents selected editing examples, including the two features shown in Fig.~\ref{fig:non_target_edit}, together with the mean absolute response changes across all 80 categories.

\begin{table}[t]
\centering
\caption{SAE response changes under target and non-target semantic edits. Individual examples show signed percentage changes relative to the original response; the final row reports mean absolute changes across all 80 categories.}
\label{tab:non_target_edit}
\small
\setlength{\tabcolsep}{5pt}
\begin{tabular}{lcc}
\toprule
Feature & Non-target & Target \\
\midrule
Artichoke (19659) & $-8.36\%$ & $-81.55\%$ \\
Border terrier (7202) & $-4.06\%$ & $-99.83\%$ \\
Quilt (18834) & $-4.21\%$ & $-49.58\%$ \\
Broccoli (15078) & $-9.62\%$ & $-40.69\%$ \\
Butternut squash (4122) & $-8.78\%$ & $-31.60\%$ \\
$\vdots$ & $\vdots$ & $\vdots$ \\
\midrule
\textbf{All 80 (mean absolute)} & $\mathbf{10.76\%}$ & $\mathbf{48.82\%}$ \\
\bottomrule
\end{tabular}
\end{table}

\section{Real-Image Semantic Ranking}
\label{app:real_image_ranking}

\paragraph{Evaluation setup.}
We evaluate whether semantic interpretations inferred from generated trajectories can predict SAE responses on real photographs.
We conduct two evaluation rounds using images from the ImageNet-1K validation set.
The evaluation covers 80 categories.
For each category and method, we use two generated trajectories, each containing five frames.
All methods are evaluated on the same real photographs.

\paragraph{Semantic description extraction.}
We use GPT-5.6-Luna (low reasoning effort) to summarize the visual changes across each method's trajectories.
The VLM identifies semantic differences between low- and high-response regions and produces corresponding LOW and HIGH descriptions.

The instructions emphasize identifying specific visual changes rather than simply naming object categories.
They also explicitly acknowledge that actual SAE responses may be non-monotonic.
When no consistent directional change is visible, the VLM is instructed to return identical LOW and HIGH descriptions with low confidence.

The key instructions include:

\begin{quote}
\small
\ttfamily
Each row is a generated trajectory, stages0to4 left to right, intended to increase one fixed model feature. Actual response can be nonmonotonic; visual change alone does not prove causality.

Avoid generic category naming as the whole explanation. If no discernible directional change exists, use identical LOW/HIGH text and low confidence, never invent progression.

ordinary describes the anchored endpoint contrast in natural scene language.
\end{quote}

\paragraph{Real-image scoring.}
We use a frozen SigLIP2 model to score the agreement between each real photograph and the inferred HIGH description.
Each image is divided into four fixed quadrants.
We compute the image-text similarity for each quadrant and average the four scores.

When an interpretation contains multiple atomic descriptions, their similarity scores are averaged.
If the LOW and HIGH descriptions are identical, we assign a neutral score.

We rank photographs by their similarity to the HIGH description, since the LOW description may capture details specific to the low-response frames.
The resulting scores are converted into ranks within each evaluation pool.
No model is trained on the evaluation photographs, and no additional ranking instruction is provided to the scoring model.

\paragraph{Image selection.}
For each category, we uniformly sample 20 photographs without replacement from its 50 validation images using a fixed random seed.
We split the sampled photographs into two disjoint groups of 10, one for each evaluation round.
All three methods are evaluated on the same group within each round.
Photo selection uses neither the measured SAE responses nor the predictions of any method.

\paragraph{Evaluation metrics.}
We measure the agreement between predicted image rankings and actual SAE responses.
For a pair of images $(i,j)$ with distinct SAE responses, let $c_{ij}$ denote the ranking agreement:
\begin{equation}
c_{ij} =
\begin{cases}
1, & \text{correct predicted order},\\
0.5, & \text{predicted tie},\\
0, & \text{incorrect predicted order}.
\end{cases}
\end{equation}

Our primary metric is response-weighted pairwise concordance:
\begin{equation}
C_w =
\frac{
\sum_{i<j,\;y_i\neq y_j}
|y_i-y_j|\,c_{ij}
}{
\sum_{i<j,\;y_i\neq y_j}
|y_i-y_j|
},
\end{equation}
where $y_i$ is the actual SAE response of image $i$.
Pairs with identical actual responses are excluded.

\paragraph{Replication results.}
Table~\ref{tab:real_ranking_replication} reports both independent evaluation rounds.
Our method consistently achieves higher weighted concordance than DiG-IN and EnergyDPS.
The independent replication achieves 70.1\%, compared with 58.1\% for DiG-IN and 60.3\% for EnergyDPS.

\begin{table}[t]
\centering
\caption{Real-image semantic ranking across two independent evaluation rounds. Values report response-weighted pairwise concordance with 95\% confidence intervals; higher is better.}
\label{tab:real_ranking_replication}
\scriptsize
\setlength{\tabcolsep}{3pt}
\begin{tabular}{lcc}
\toprule
Method & First Round (95\% CI) & Replication (95\% CI) \\
\midrule
DiG-IN & 60.7\% [53.1\%, 68.1\%] & 58.1\% [51.6\%, 64.5\%] \\
EnergyDPS & 61.3\% [53.2\%, 68.9\%] & 60.3\% [52.7\%, 67.7\%] \\
\textbf{Ours} & \textbf{71.1\%} [64.8\%, 77.2\%] & \textbf{70.1\%} [64.5\%, 76.0\%] \\
\bottomrule
\end{tabular}
\end{table}

\section{Additional Ablation Results}
\label{app:ablation}

We further evaluate the contribution of the paired training objective to SAE response control.
Table~\ref{tab:pair_ablation} reports the normalized response error, Spearman correlation, pairwise ordering agreement, and achieved endpoint progress.

\begin{table}[t]
\centering

\caption{Effect of paired learning on SAE response control.
MAE (Mean Absolute Error) measures the average absolute difference between requested and actual SAE responses.
Spearman measures the rank correlation between requested and actual responses.
Order measures pairwise non-decreasing agreement, while Progress measures the achieved response change relative to the requested change.}

\label{tab:pair_ablation}
\small
\setlength{\tabcolsep}{4pt}
\begin{tabular}{lcccc}
\toprule
Pair loss & MAE $\downarrow$ & Spearman $\uparrow$ & Order $\uparrow$ & Progress $\uparrow$ \\
\midrule
w/o & 0.558 & 0.441 & 72.8\% & 8.9\% \\
\textbf{w/} & \textbf{0.298} & \textbf{0.859} & \textbf{90.0\%} & \textbf{74.2\%} \\
\bottomrule
\end{tabular}
\end{table}

Without paired learning, the model exhibits substantially weaker response control, and the resulting visual changes fail to form meaningful trajectories.
In particular, the achieved endpoint progress drops to 8.9\%, indicating that the generated changes are largely disconnected from the requested SAE responses.

\section{Confidence Intervals}
\label{app:confidence_intervals}

We compute 95\% confidence intervals by bootstrapping the 80 evaluation categories with replacement, using categories rather than individual images or image pairs as the resampling unit.
Each bootstrap sample contains 80 category draws, and we recompute the aggregate metric for each sample.
The 2.5th and 97.5th percentiles of the bootstrap distribution define the interval endpoints.
For paired differences, the same sampled categories are used for our method and the baseline.

Table~\ref{tab:trajectory_metric_ci} reports each method's trajectory scores and 95\% confidence intervals.

\begin{table*}[t]
\centering
\caption{Trajectory metrics by method. Brackets contain 95\% confidence intervals.}
\label{tab:trajectory_metric_ci}
\small
\begin{tabular}{lccc}
\toprule
Metric & DiG-IN & EnergyDPS & Ours \\
\midrule
MP & 0.4653 [0.4098, 0.5209] & 0.4722 [0.4259, 0.5185] & 0.5486 [0.4977, 0.5996] \\
Strength & 0.5808 [0.5108, 0.6507] & 0.6604 [0.5997, 0.7187] & 0.6892 [0.6217, 0.7541] \\
Uniformity & 0.5550 [0.5500, 0.5599] & 0.6162 [0.6081, 0.6238] & 0.6715 [0.6651, 0.6776] \\
Overall & 0.5101 [0.4555, 0.5646] & 0.5442 [0.5029, 0.5849] & 0.6101 [0.5608, 0.6586] \\
Coherence & 2.583 [2.420, 2.746] & 2.292 [2.146, 2.438] & 3.210 [3.050, 3.363] \\
Continuity & 2.875 [2.736, 3.007] & 1.583 [1.441, 1.736] & 3.090 [2.906, 3.271] \\
\bottomrule
\end{tabular}
\end{table*}

Table~\ref{tab:trajectory_difference_ci} reports paired differences in trajectory metrics.

\begin{table}[t]
\centering
\caption{Paired differences in trajectory metrics (Ours minus baseline) with 95\% confidence intervals.}
\label{tab:trajectory_difference_ci}
\scriptsize
\setlength{\tabcolsep}{3pt}
\begin{tabular}{llcc}
\toprule
Metric & Baseline & Difference & 95\% CI \\
\midrule
Overall & DiG-IN & $+0.1000$ & $[+0.0421, +0.1579]$ \\
Overall & EnergyDPS & $+0.0659$ & $[+0.0096, +0.1206]$ \\
Coherence & DiG-IN & $+0.627$ & $[+0.419, +0.839]$ \\
Coherence & EnergyDPS & $+0.918$ & $[+0.741, +1.092]$ \\
Continuity & DiG-IN & $+0.215$ & $[-0.007, +0.430]$ \\
Continuity & EnergyDPS & $+1.507$ & $[+1.285, +1.729]$ \\
\bottomrule
\end{tabular}
\end{table}

Table~\ref{tab:semantic_transfer_ci} reports the AUROC
and mean response difference, with 95\% confidence intervals,
for all seven semantic transfer settings (our method and six comparisons).
For Top-k interpretation ($k=5$), Independent samples uses the highest-response images from independent generation, while Population samples uses the highest-response images from our search population.
These intervals describe each method's scores.

\begin{table*}[t]
\centering
\caption{\textbf{Confidence intervals for independent semantic transfer.}
Brackets indicate 95\% CIs.
AUROC is in percent; $\Delta r$ is the mean response difference.
Higher is better.}
\label{tab:semantic_transfer_ci}
\small
\setlength{\tabcolsep}{6pt}
\begin{tabular*}{\textwidth}{@{\extracolsep{\fill}}lcc@{}}
\toprule
Method & AUROC [95\% CI] $\uparrow$
       & $\Delta r$ [95\% CI] $\uparrow$ \\
\midrule
\rowcolor[gray]{0.93}
\multicolumn{3}{l}{\textbf{Trajectory interpretation}} \\
\textbf{Ours}
& \textbf{72.92} [68.30, 77.08]
& $\mathbf{+0.4770}$ [$+0.3682$, $+0.6137$] \\
DiG-IN
& 58.85 [53.88, 61.48]
& $+0.1432$ [$+0.1012$, $+0.1919$] \\
EnergyDPS
& 61.20 [55.30, 66.08]
& $-0.0272$ [$-0.1073$, $+0.0627$] \\
\addlinespace[3pt]
\rowcolor[gray]{0.93}
\multicolumn{3}{l}{\textbf{Conventional feature visualization}} \\
DiG-IN
& 58.85 [54.85, 64.17]
& $+0.2135$ [$+0.1302$, $+0.3418$] \\
EnergyDPS
& 59.72 [54.18, 65.92]
& $+0.1325$ [$+0.0048$, $+0.3094$] \\
\addlinespace[3pt]
\rowcolor[gray]{0.93}
\multicolumn{3}{l}{\textbf{Top-k image interpretation}} \\
Independent samples
& 60.42 [54.93, 67.61]
& $+0.0461$ [$-0.0221$, $+0.1037$] \\
Population samples
& 56.77 [52.63, 61.31]
& $+0.0230$ [$-0.0784$, $+0.1345$] \\
\bottomrule
\end{tabular*}
\end{table*}

Table~\ref{tab:semantic_difference_ci} reports paired differences between our method and each comparison, with 95\% confidence intervals.
All six paired 95\% confidence intervals lie above zero for both AUROC and $\Delta r$. Across the evaluated trajectory, conventional visualization, and Top-k baselines, our trajectories yield interpretations that better distinguish high- from low-attribute images and predict larger SAE response gaps on independently generated images.

\begin{table*}[t]
\centering
\caption{Paired differences in independent semantic transfer (Ours minus comparison). Brackets indicate 95\% CIs. AUROC differences are in percentage points; $\Delta r$ differences are in response units.}
\label{tab:semantic_difference_ci}
\small
\setlength{\tabcolsep}{6pt}
\begin{tabular*}{\textwidth}{@{\extracolsep{\fill}}lcc@{}}
\toprule
Comparison & AUROC difference [95\% CI] & $\Delta r$ difference [95\% CI] \\
\midrule
\rowcolor[gray]{0.93}
\multicolumn{3}{l}{\textbf{Trajectory interpretation}} \\
DiG-IN & $+14.07$ [$+10.77$, $+20.54$] & $+0.3337$ [$+0.2168$, $+0.4799$] \\
EnergyDPS & $+11.72$ [$+4.68$, $+17.82$] & $+0.5041$ [$+0.3680$, $+0.6654$] \\
\addlinespace[3pt]
\rowcolor[gray]{0.93}
\multicolumn{3}{l}{\textbf{Conventional feature visualization}} \\
DiG-IN & $+14.07$ [$+7.89$, $+20.04$] & $+0.2635$ [$+0.1528$, $+0.4509$] \\
EnergyDPS & $+13.20$ [$+6.86$, $+19.91$] & $+0.3445$ [$+0.2135$, $+0.3866$] \\
\addlinespace[3pt]
\rowcolor[gray]{0.93}
\multicolumn{3}{l}{\textbf{Top-k image interpretation}} \\
Independent samples & $+12.50$ [$+6.25$, $+18.17$] & $+0.4309$ [$+0.3402$, $+0.5305$] \\
Population samples & $+16.15$ [$+10.88$, $+22.13$] & $+0.4540$ [$+0.3265$, $+0.5630$] \\
\bottomrule
\end{tabular*}
\end{table*}

\section{Computational Cost}
\label{app:computational_cost}

We measured the runtimes in Table~\ref{tab:computational_cost} on a single NVIDIA A800 80\,GB PCIe GPU per run with text CFG set to 4.

\begin{table*}[t]
\centering
\caption{Computational cost of trajectory generation. The first image includes preparation. PFLOP estimates count supported linear, convolution, and attention operations.}
\label{tab:computational_cost}
\small
\setlength{\tabcolsep}{6pt}
\begin{tabular}{lcccc}
\toprule
Method & \shortstack{First-image time\\including preparation} & \shortstack{Additional-image\\time} & \shortstack{First-image PFLOPs\\including preparation} & \shortstack{Additional-image\\PFLOPs} \\
\midrule
Ours (LoRA + mask, 300 steps) & 7.58 min & 8.24 s & 39.78 & 0.79 \\
DiG-IN & 3.74 min & 3.67 min & 16.16 & 16.16 \\
EnergyDPS & 24.67 s & 23.11 s & 1.56 & 1.56 \\
\bottomrule
\end{tabular}
\end{table*}

\twocolumn[{%
\begin{minipage}{\textwidth}
    \centering
    \includegraphics[width=.72\linewidth]{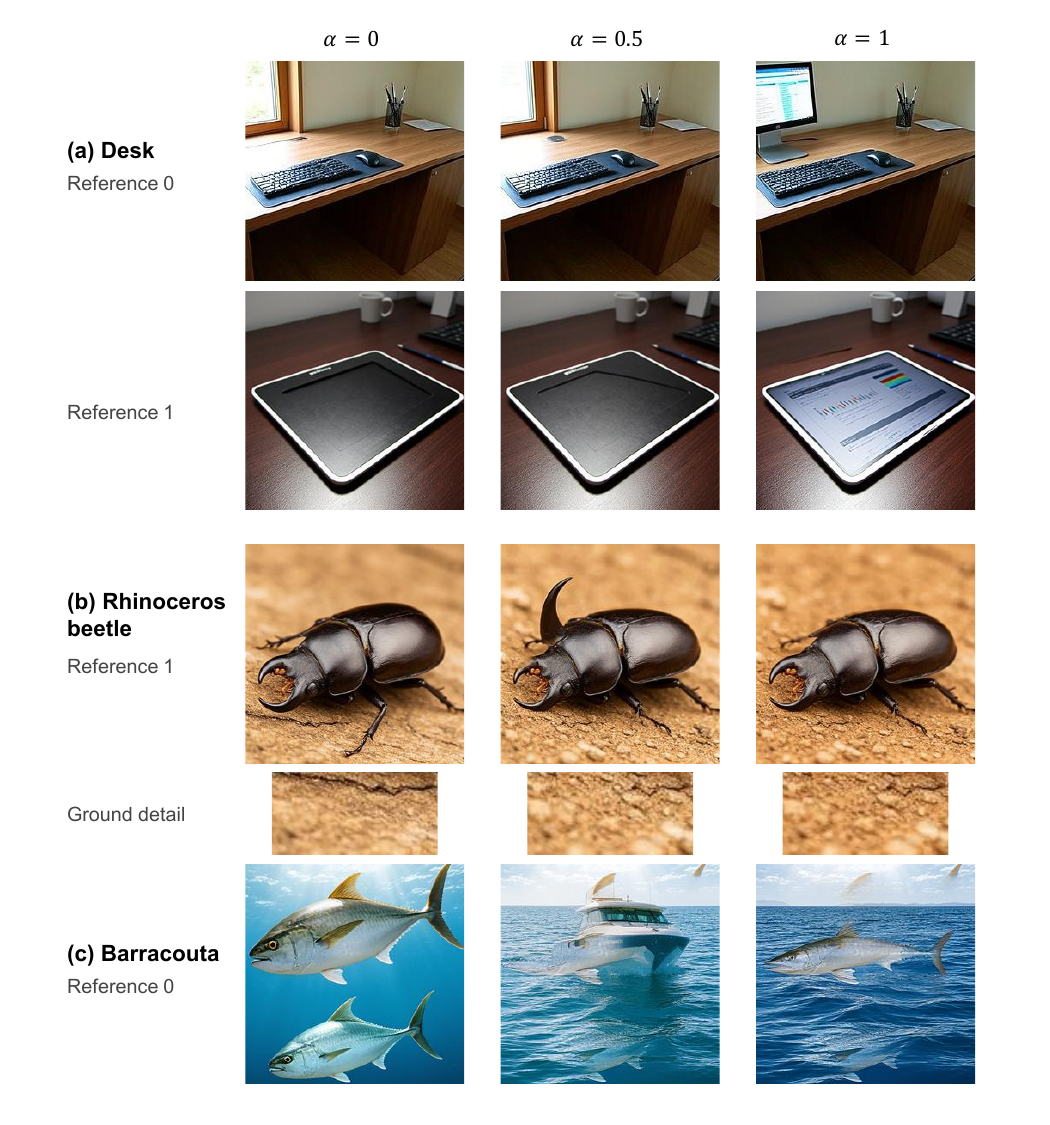}
    \captionof{figure}{\textbf{Desk, beetle, and barracouta trajectories.}
    The three frames use target interpolation fractions $\alpha=0$, $0.5$, and $1$.
    The beetle insets magnify a fixed ground region.}
    \label{fig:failure_cases}
\end{minipage}\par\vspace{0.8em}%
}]

\section{Discussion of Failure Cases}
\label{app:failure_cases}

\begin{figure*}[!t]
    \centering
    \includegraphics[width=\linewidth]{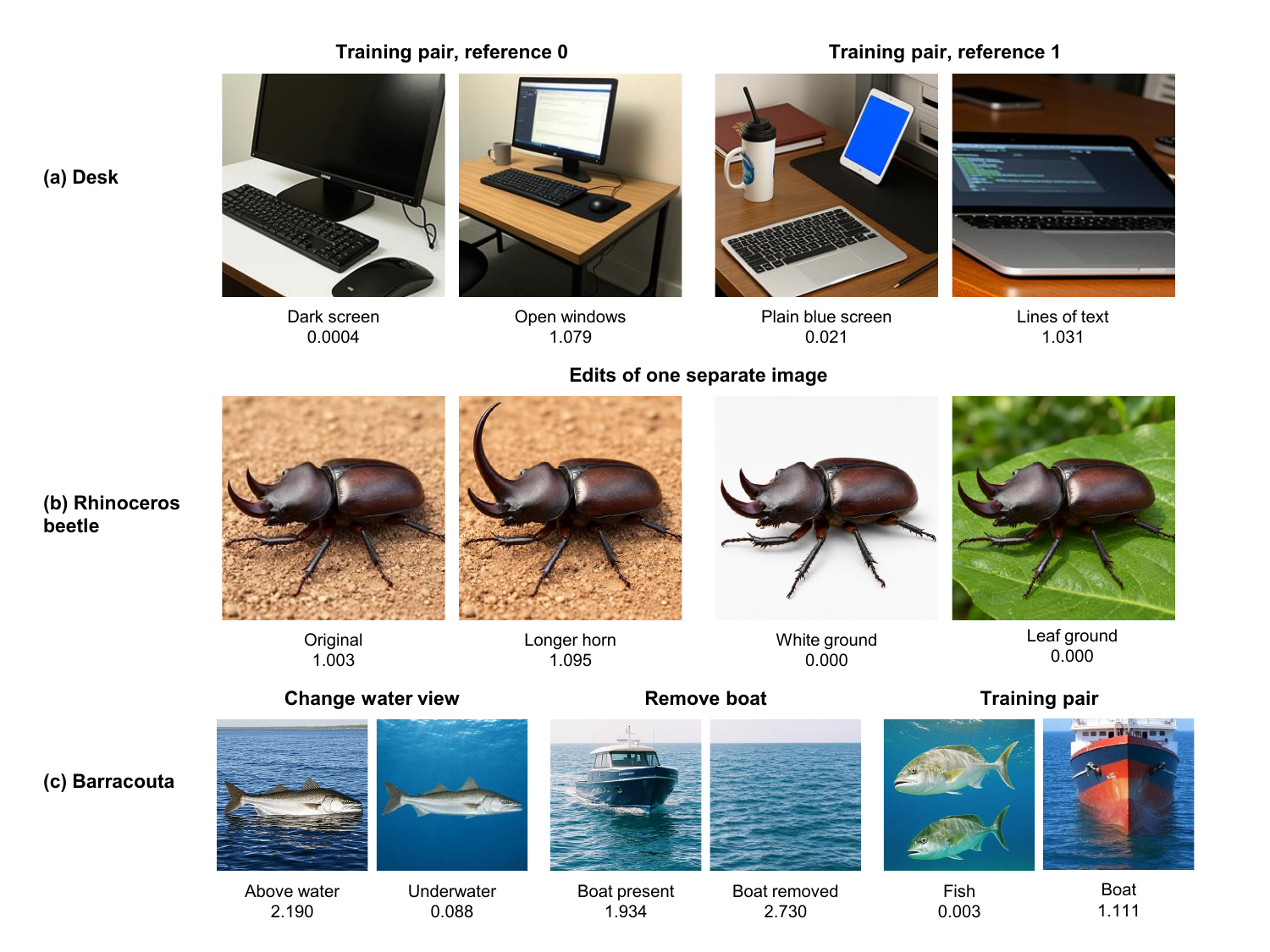}
    \caption{\textbf{Training pairs and targeted edits for the three trajectories.}
    Values are measured responses for the feature in each row.
    Panel (a) shows one training pair for each desk reference.
    Panel (b) compares three generative edits of the same separate beetle image.
    Panel (c) shows a water-view edit on a separate fish image, boat removal from an unmasked replay, and a fish--boat training pair.}
    \label{fig:failure_diagnostics}
\end{figure*}

A trajectory can move the SAE response in the requested direction and still leave the underlying visual change ambiguous. A scalar target can be reached through several edits, and the training pairs can vary along multiple visual dimensions at once. This creates three distinct difficulties in interpreting a trajectory. A shared cue can take different forms across references, a striking change can overshadow a subtler cue, and the identity of an object can change even as the response rises at every sampled step. We examine these cases using the archived training pairs and separate image edits in Fig.~\ref{fig:failure_diagnostics}.

\paragraph{Desk (5749).}
The two desk references show different ways of introducing similar screen content (Fig.~\ref{fig:failure_cases}(a)).
In reference 0, a monitor displaying windows appears as the response condition increases.
The addition of the monitor is the most conspicuous change and, when viewed alone, can suggest an edit related to monitor presence.
In reference 1, a tablet-like device is already present; its dark surface changes to a display with dashboard-like content while the device remains in place.
The visible difference between the trajectories is therefore whether the displayed content is introduced through a new object or through a change to an existing object.

The archived training pairs help connect these two outcomes (Fig.~\ref{fig:failure_diagnostics}(a)).
For reference 0, a dark screen and a screen displaying open windows have responses of approximately $0.0004$ and $1.079$.
For reference 1, a plain blue screen and a screen containing lines of text have responses of approximately $0.021$ and $1.031$.
Across both pairs, the higher-response image contains structured screen content.
This common pattern is consistent with the changes in both trajectories, despite the different devices on which the content appears.
In this case, the reference-dependent introduction of a whole monitor makes the first trajectory look substantially different from the second, where the edit remains within the existing device.

\paragraph{Rhinoceros beetle (18779).}
The most prominent change in the beetle trajectory is a large horn that appears near the midpoint and disappears again at the endpoint (Fig.~\ref{fig:failure_cases}(b)).
This transient change draws attention to the beetle's shape and makes the visual progression less consistent.
At the same time, the sandy foreground changes in less conspicuous ways, including the cracks and grain structure visible in the fixed ground crop.
Looking only at the full images can therefore cause the temporary horn to dominate the reader's impression of the edit.

The separate editing comparisons show a much larger response change for the ground replacements than for the horn modification (Fig.~\ref{fig:failure_diagnostics}(b)).
Starting from the same source image with a response of $1.003$, lengthening the horn raises the response to $1.095$.
Replacing the sandy ground with a white surface or green leaves instead reduces the response to zero in both cases.
These results support a strong contribution from the setting in this example.
They also help explain why the visually striking horn should not be treated as the main change associated with the response.
The failure case is the additional, transient horn modification: it accompanies the scene changes and disrupts the visual progression, although the ground edits produce much larger response differences in the separate comparisons.

\paragraph{Barracouta (2457).}
The barracouta trajectory exhibits a temporary change in object identity while the measured response continues to increase.
The response rises from $0.005$ at the start to $2.395$ at the endpoint, but a motorboat appears in place of the upper fish near the midpoint, with fish-like fragments remaining around it (Fig.~\ref{fig:failure_cases}(c)).
The full five-frame record shows that both fish are still visible over a rippled water surface at $\alpha=0.25$, when the response has already reached $1.80$.
Thus, a substantial response increase occurs before the boat appears; the temporary substitution interrupts a trajectory that has already begun changing the surrounding water view.

The separate image edits help relate the response changes to that scene context (Fig.~\ref{fig:failure_diagnostics}(c)).
Changing an above-water fish scene to an underwater view reduces the response from $2.19$ to $0.09$.
Removing a boat and its wake from an above-water view increases the response from $1.93$ to $2.73$.
The latter comparison is particularly useful because it shows that the boat itself is not required for the image to retain a high response.
Together, these observations support the water view as a shared cue across the fish and boat images.

The training pairs provide a plausible explanation for the temporary substitution.
Of the 48 directed pairs, 13 connect an underwater fish image to a fish at the surface, while nine connect an underwater fish image to a boat at the surface.
In those nine pairs, the change in water view is accompanied by a change in object identity.
The adapter therefore receives examples in which both changes occur together, which may encourage a similar substitution during trajectory generation.
The substitution also occurs in the replay without the spatial mask.
In this example, increasing the response and changing the water view are accompanied by an unwanted intermediate object change, even though a fish is present again at the endpoint.